\documentclass[10pt,twocolumn,letterpaper]{article}
\PassOptionsToPackage{table}{xcolor}
\usepackage[pagenumbers]{cvpr} 

\usepackage{graphicx}
\usepackage{booktabs}
\usepackage{multirow}
\usepackage{amsmath}
\usepackage{amssymb}

\definecolor{cvprblue}{rgb}{0.21,0.49,0.74}
\usepackage[pagebackref,breaklinks,colorlinks,allcolors=cvprblue]{hyperref}

\title{OERG: Odd–Even Response Geometry for Efficient Test-Time Adversarial Defense of VLMs}

\author{
Hongru Huang$^{1}$,
Chi-Man Pun$^{1}$,
Jielun Huang$^{1}$,
Guoheng Huang$^{2}$\\[0.5em]
$^{1}$University of Macau\\
$^{2}$Guangdong University of Technology
}

\begin{document}

\maketitle


\begin{abstract}
Vision-language models (VLMs) exhibit strong zero-shot generalization but remain vulnerable to adversarial perturbations. Recent test-time defenses exploit feature variations from randomly augmented views to guide adversarial restoration, yet the underlying mechanisms of variations remain poorly understood. Consequently, they often rely on numerous views to improve adversarial robustness, resulting in substantial inference overhead. Motivated by this concern, we investigate whether local responses of the visual encoder
can guide adversarial sample restoration without extensive view augmentation. In this work, we probe a frozen visual encoder using paired symmetric random perturbations applied to input images, and decompose the feature responses into odd and even components. We find that, compared with clean samples, adversarial samples exhibit a larger reduction in even-response energy than in odd-response energy, showing a distinctive imbalance in local feature geometry. Motivated by this observation, we propose Odd–Even Response Geometry (OERG), which consists of three modules: Odd–Even Response Balance Detection (OEBD), Even-Response-Guided Restoration (EGR), and Semantic Score Trajectory Readout (SSTR). Specifically, OEBD computes an odd-even balance score to identify suspicious inputs. EGR uses even-response energy to guide single-step restoration. SSTR further extrapolates restoration-induced class-score displacements to refine predictions. OERG uses local odd–even responses to jointly guide adversarial detection and restoration without multi-view augmentation. Extensive experiments across eight datasets and three CLIP backbones demonstrate that OERG achieves strong adversarial robustness with lower inference latency. 

\end{abstract}


\begin{figure}[t]
    \centering
    \includegraphics[width=\linewidth]
    {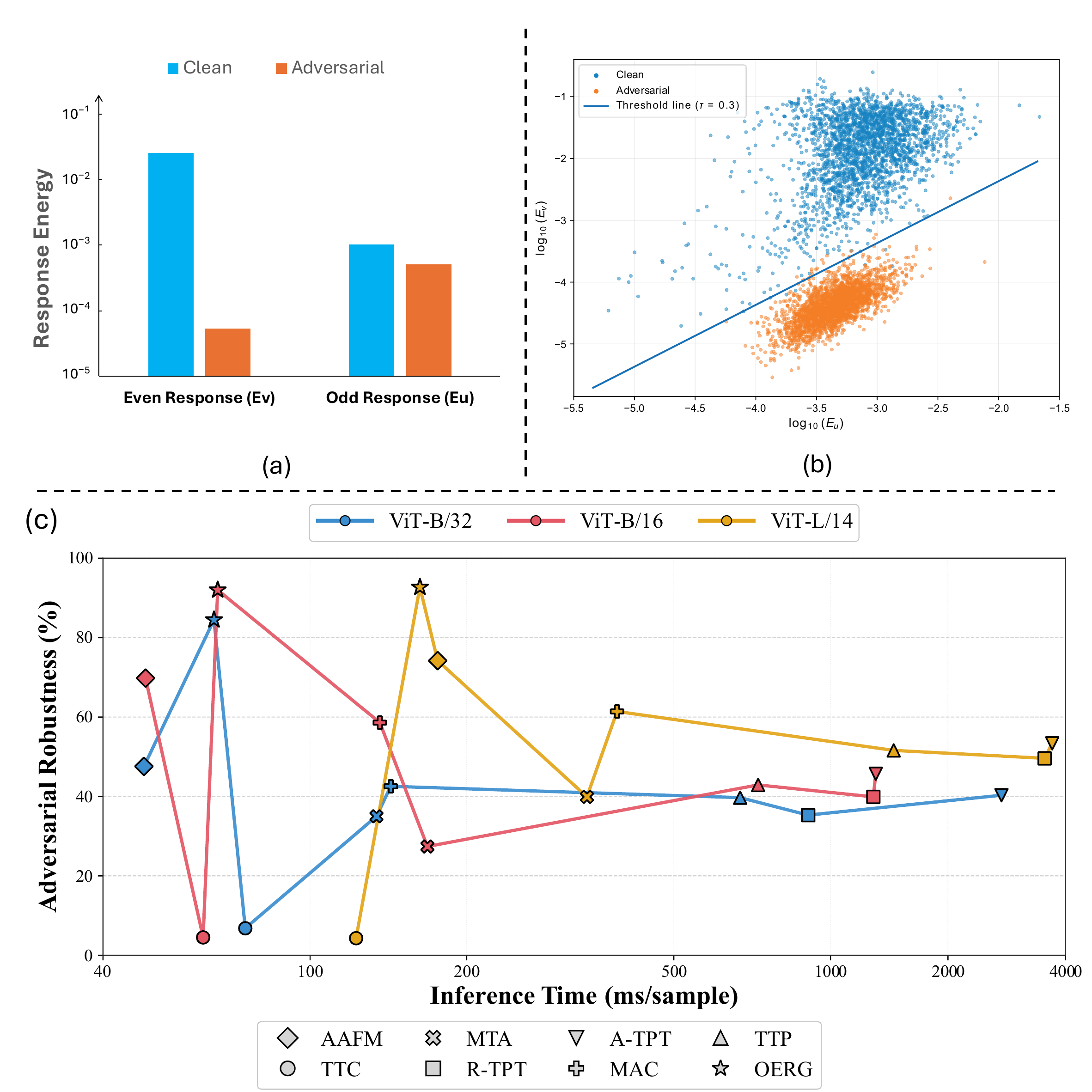}
    \caption{
    (a) Comparison of odd- and even-response energies
for clean and adversarial samples on Caltech101
using CLIP ViT-B/32 under PGD-100 attacks.
    (b) Distribution of clean and adversarial samples
    in the $(\log_{10} E_u,\log_{10} E_v)$ plane
    on Caltech101 under PGD-100 attacks using CLIP ViT-B/32.
    (c) Robustness-efficiency comparison of test-time
defenses under PGD-100 attacks. Colors distinguish
three CLIP backbones, while marker shapes denote different
defense methods. Adversarial robustness represents
the average robust accuracy across eight datasets
for each backbone, while inference time (ms/sample)
is measured on DTD using an NVIDIA A40 GPU.
    }
    \label{fig:motivation}
\end{figure}

\section{Introduction}
Vision-language models (VLMs), such as CLIP~\cite{radford2021learning}, learn transferable visual representations from large-scale image-text supervision and enable zero-shot recognition across diverse downstream tasks. Despite their strong generalization, these models remain vulnerable to small adversarial perturbations that can significantly disrupt image recognition~\cite{szegedy2014intriguing, goodfellow2015explaining, schlarmann2023foundation, ilyas2019adversarial}. Adversarial training provides an effective defense strategy~\cite{madry2018towards}, and robust CLIP fine-tuning methods such as TeCoA~\cite{mao2023understanding} and FARE~\cite{schlarmann2024robust} extend this approach to vision-language representations. However, these approaches require additional optimization of pretrained encoders, and some
rely on adversarial examples or task-specific
supervision, which may limit their applicability
when model updates are restricted.

In contrast, recent studies have increasingly explored test-time defenses to improve adversarial robustness without updating pretrained visual encoders~\cite{sheng2025rtpt,wang2025tapt,xing2025ttc,kim2026mac,li2026ttp}. Among these approaches, many exploit feature variations induced by input perturbations or transformations to guide adversarial correction. However, the underlying mechanisms of these variations remain poorly understood and responses induced by random augmentations are stochastic. Consequently, these methods rely on numerous augmented views to improve adversarial robustness, resulting in substantial inference overhead. 
This motivates us to investigate whether the internal feature representations of the visual encoder can provide useful guidance for adversarial sample restoration without relying on extensive views.

To explore this possibility, we investigate the local feature responses of a frozen visual encoder to small input perturbations. Specifically, we evaluate the visual encoder on the original input $x$ and its symmetrically perturbed versions $x+\delta$ and $x-\delta$, where $\delta$ denotes a small random perturbation. We then decompose the resulting local feature responses into odd and even components. The odd response primarily captures first-order local variations, whereas the even response is dominated by second-order variations. Compared with clean samples, adversarial samples exhibit a greater reduction in even-response energy $E_v$ than in odd-response energy $E_u$, as shown in Fig.~\ref{fig:motivation}(a). 
The corresponding distributions in Fig.~\ref{fig:motivation}(b) reveal a clear distinction between clean and adversarial samples under PGD-100 attacks on Caltech101.
This observation motivates the use of the
odd-even balance score $B$ for adversarial detection.
Our key insight is that clean samples may lie in
locally high-response neighborhoods, where
opposite probes induce relatively strong and
similarly aligned feature displacements.
Adversarial perturbations may shift clean samples
toward less responsive neighborhoods while
altering this directional alignment, producing
weaker and more antiparallel feature responses.
We hypothesize that the reduced response magnitudes lower both odd- and even-response energies, while the altered directional alignment leads to a disproportionately stronger suppression of the even component.

Motivated by this finding, we propose
Odd-Even Response Geometry (OERG),
an efficient test-time defense framework consisting of three interconnected modules:
Odd-Even Response Balance Detection (OEBD),
Even-Response-Guided Restoration (EGR), and
Semantic Score Trajectory Readout (SSTR).
Specifically, the OEBD module uses the balance score $B$ to detect suspicious inputs.
For detected inputs, EGR performs a single-step update along the positive sign-gradient direction of $E_v$. Furthermore, the class-score trajectory induced by EGR provides additional information for prediction refinement. SSTR exploits this information by extrapolating the class-score displacement between the original and restored inputs, refining the final prediction without further modifying the image. Using only a single pair of symmetric probes, OERG leverages local feature responses geometry to guide adversarial detection, input restoration, and prediction refinement. As shown in Fig.~\ref{fig:motivation}(c), OERG achieves strong adversarial robustness while maintaining efficient inference.

Our main contributions are summarized as follows:
\begin{itemize}
    \item We reveal that, compared with clean samples,
adversarial samples exhibit a substantially greater
reduction in even-response energy than in odd-response
energy. OERG exploits this odd-even response geometry to
guide adversarial detection and input restoration.

    \item We develop three complementary modules for
adversarial detection, restoration, and prediction
refinement. OEBD identifies suspicious inputs through
odd-even energy balance, EGR performs single-step
input correction using the positive gradient of
even-response energy, and SSTR exploits restoration-induced class-score displacement to refine predictions.

    \item Extensive experiments across eight fine-grained
classification benchmarks show that OERG achieves
the highest average PGD-100 robust accuracies among
the compared methods, reaching 84.0\%, 92.0\%,
and 92.7\% with ViT-B/32, ViT-B/16, and
ViT-L/14, respectively.
These results demonstrate OERG's strong adversarial
robustness while maintaining efficient inference.
\end{itemize}


\section{Related work}

\subsection{Adversarial attacks and defenses}

Adversarial examples expose the vulnerability of deep neural networks to small, imperceptible perturbations~\cite{szegedy2014intriguing, goodfellow2015explaining, fawzi2018empirical, moosavi2019curvature, qin2019local}. White-box attacks, including FGSM~\cite{goodfellow2015explaining}, PGD~\cite{madry2018towards}, and CW~\cite{carlini2017towards}, exploit gradient information to manipulate model predictions~\cite{kurakin2017adversarial}. AutoAttack~\cite{croce2020reliable} provides a standardized evaluation suite, while query-based attacks such as Square Attack~\cite{andriushchenko2020square} offer complementary black-box evaluations.
To defend against these threats, adversarial training
has been widely adopted to improve model robustness
by incorporating adversarial examples during
optimization~\cite{madry2018towards, zhang2019trades, tramer2018ensemble}.
For vision-language models, methods such as
TeCoA~\cite{mao2023understanding},
PMG-AFT~\cite{wang2024pretrained}, and
FARE~\cite{schlarmann2024robust}
extend adversarial fine-tuning to CLIP representations.
However, these approaches require additional optimization and modifications to pretrained encoders, which may be impractical when model updates are restricted.
Our work focuses on test-time defense, where the pretrained vision-language model remains frozen and input-specific correction is performed during inference.

\subsection{Test-time defense for vision-language models}
Recent test-time defenses for vision-language models
have explored various strategies to improve adversarial
robustness without retraining pretrained encoders~\cite{Mirza_2026_CVPR, pmlr-v306-kim26bt}.
MTA~\cite{zanella2024mta} aggregates visual representations from multiple
augmented views through robust mean-shift estimation,
while R-TPT~\cite{sheng2025rtpt} optimizes textual
prompts and employs reliability-weighted view
aggregation.
A-TPT~\cite{hai2026atpt} uses attention-guided spatially varying augmentations and multi-view ensemble for prompt tuning and inference. 
DBD~\cite{liu2026dbd} uses multiple input
transformations to estimate a defense direction
and guide feature reconstruction based on a
DB-score.
MAC~\cite{kim2026mac} extends input-space correction to multiple
augmented views with corruption-aware weighting.
TTP~\cite{li2026ttp} adopts a selective defense strategy, detecting
adversarial samples through padding-induced feature
shifts before applying test-time trainable-padding adaptation.
Despite these advances, existing methods often rely
on multiple augmented views, increasing inference
overhead. This motivates us to explore local feature
responses as a shared cue for adversarial detection
and input restoration.

\subsection{Perturbation-induced feature variations}
Perturbation-induced feature variations have emerged as informative cues for test-time adversarial defense, with different approaches exploiting these variations for adversarial correction.  
AAFM~\cite{tong2026aom} utilizes noise-averaged visual features
as references for adaptive feature movement
to improve adversarial robustness.
Defend-CLIP~\cite{brahma2026defendclip} exploits noise-induced feature drift
for adversarial detection and feature-space
restoration.
ReACT-CLIP~\cite{malik2026reactclip} further leverages feature drift across
different noise levels to adapt correction strength
and combines it with prediction instability
for selective intervention. In this work, our method OERG investigates local feature responses under symmetric input perturbations, exploiting their odd-even energy imbalance for adversarial detection and restoration.

\section{Method}
\label{sec:method}

\subsection{Preliminaries}
\label{sec:preliminaries}

CLIP~\cite{radford2021learning} consists of
a visual encoder $f_v$ and a text encoder $f_t$
that map images and text into a shared
embedding space.
Given an input image $x$, we define its
normalized visual representation as
\begin{equation}
h(x)
=
\frac{f_v(x)}{\|f_v(x)\|_2}.
\label{eq:normalized_feature}
\end{equation}
For a zero-shot classification task with $C$ classes,
we construct a textual prompt for each class
using the template ``a photo of a \{class\}.''
Let $w_c$ denote the normalized text embedding
of class $c$, obtained from the corresponding
prompt using the text encoder $f_t$.
The zero-shot classification score is
computed as
\begin{equation}
S_c(x)
=
h(x)^\top w_c.
\label{eq:clip_prediction}
\end{equation}
The predicted class is given by
$\hat{y}(x)=\arg\max_c S_c(x)$.


\subsection{Overview}
\begin{figure*}[t]
    \centering
    \includegraphics[width=\textwidth]{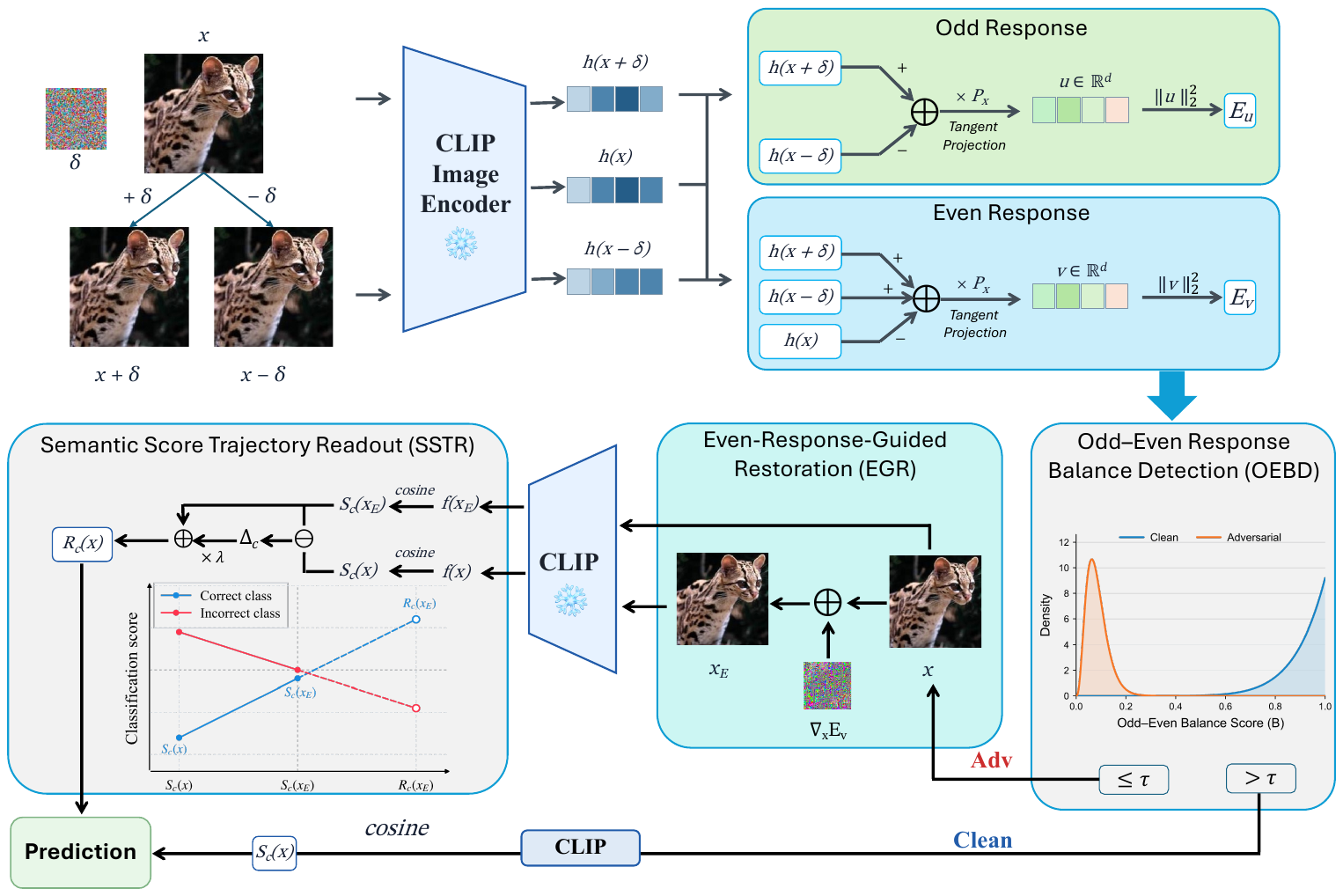}
    \caption{
Overview of the proposed OERG framework.
    A randomly sampled perturbation $\delta$ is
    used to construct a single pair of symmetric
    probes $x+\delta$ and $x-\delta$, which are
    processed by the CLIP image encoder
    to extract local odd-even feature responses.
    OEBD analyzes these responses to compute
    the detection score $B$.
    Inputs satisfying $B\leq\tau$ are routed
    to EGR for single-step restoration along
    the positive gradient-sign direction of $E_v$.
    SSTR then refines the prediction by exploiting
    the class-score changes induced by restoration.
    Inputs satisfying $B(x)>\tau$ bypass
    restoration and retain their original predictions.
    }
    \label{fig:framework}
\end{figure*}

We propose Odd–Even Response Geometry (OERG), an efficient test-time adversarial defense framework that jointly performs adversarial detection, input restoration, and prediction refinement using local feature responses of the visual encoder.
As illustrated in Fig.~\ref{fig:framework}, we probe the encoder using the original input $x$ and its symmetrically perturbed versions $x+\delta$ and $x-\delta$, and decompose the resulting local feature responses into odd and even components. 
Based on these responses, OEBD computes an odd-even balance score \(B\) from the decomposed responses to identify suspicious inputs.
For detected inputs, EGR performs a single-step
correction along the positive gradient direction
of the even-response energy $E_v(x)$, producing
a restored input $x_{E}$.
SSTR then extrapolates the class-score displacement
between the original and restored inputs to refine
the final prediction.
Inputs not identified as suspicious retain their
original predictions, avoiding unnecessary
intervention.

\subsection{Odd-even local response decomposition}
\label{sec:odd_even}

Given the normalized visual representation $h(x)$
defined in Eq.~\eqref{eq:normalized_feature},
we investigate its local response using a pair
of symmetric probes $x+\delta$ and $x-\delta$,
where $\delta$ is a small random perturbation
satisfying $\|\delta\|_\infty\leq\epsilon_p$.
Assuming sufficient local smoothness, the
Taylor expansion of $h(x)$ gives
\begin{equation}
\begin{aligned}
h(x\pm\delta)
={}&h(x)\pm J_h(x)\delta
+\frac{1}{2}H_h(x)[\delta,\delta]\\
&\pm\frac{1}{6}D^3h(x)[\delta,\delta,\delta]
+O(\|\delta\|^4),
\end{aligned}
\label{eq:taylor_expansion}
\end{equation}
where $J_h(x)$ and $H_h(x)$ denote the
Jacobian and Hessian of $h(x)$, respectively,
and $D^3h(x)$ denotes its third-order
derivative.

The symmetric difference cancels the
even-order terms, whereas the symmetric
average removes the odd-order terms.
This naturally separates local feature
variations into odd and even components.
Since $h(x)$ lies on the unit hypersphere,
we focus on feature variations tangent to
this hypersphere. The tangent-space
projection matrix is defined as
\begin{equation}
P_x=I-h(x)h(x)^\top,
\label{eq:projection}
\end{equation}
where $I$ is the identity matrix.
We define the odd and even responses as
\begin{equation}
\begin{aligned}
u(x,\delta)
&=
P_x\frac{h(x+\delta)-h(x-\delta)}{2},\\
v(x,\delta)
&=
P_x\left[
\frac{h(x+\delta)+h(x-\delta)}{2}
-h(x)
\right].
\end{aligned}
\label{eq:odd_even_response}
\end{equation}
According to Eq.~\eqref{eq:taylor_expansion},
the odd response primarily captures first-order feature variations, whereas the even response is dominated by second-order variations in the local tangent space.
We define the
odd- and even-response energies as
\begin{equation}
\begin{aligned}
E_u(x)
&=\|u(x,\delta)\|_2^2,\\
E_v(x)
&=\|v(x,\delta)\|_2^2.
\end{aligned}
\label{eq:response_energies}
\end{equation}

\subsection{Odd-even response balance detection}
\label{sec:B_detector}

To quantify the relative suppression of
even-response energy, we define the
odd-even balance score as
\begin{equation}
B(x)
=
\frac{
E_v(x)
}{
E_u(x)+E_v(x)+\varepsilon
},
\label{eq:B}
\end{equation}
where $\varepsilon>0$ is a small constant
for numerical stability.
The score measures the relative contribution
of even-response energy to the total local
response energy.
A lower $B(x)$ indicates greater relative suppression of even-response energy compared with odd-response energy, providing a discriminative cue for adversarial detection.

OEBD identifies suspicious inputs using
a threshold $\tau$.
Inputs satisfying $B(x)\leq\tau$ are
passed to EGR for restoration, followed
by SSTR for prediction refinement.
Inputs with $B(x)>\tau$ bypass restoration
and retain their original predictions,
avoiding unnecessary modifications to clean
samples and helping preserve clean
classification accuracy.

\subsection{Even-response-guided restoration}
\label{sec:ev_restoration}

The stronger relative suppression of $E_v$
under adversarial perturbations motivates
its use as a test-time correction signal.
We hypothesize that the gradient of $E_v$ provides a more effective restoration direction than that of $E_u$.
For an input satisfying $B(x)\leq\tau$,
EGR performs a single sign-gradient ascent step on $E_v$:
\begin{equation}
x_{E}
=
\operatorname{clip}_{[0,1]}
\left(
x+
\alpha
\operatorname{sign}
\left(
\nabla_x E_v(x)
\right)
\right),
\label{eq:ev_restoration}
\end{equation}
where $\alpha$ controls the restoration
strength and $\operatorname{clip}_{[0,1]}$
restricts the resulting image to the
valid pixel range.
Since $E_v$ is derived from local visual responses rather than class scores, the resulting correction does not depend on the predicted class.
The effectiveness of the positive $E_v$
gradient direction is evaluated against
alternative gradient directions and
random-sign updates in
Sec.~\ref{sec:ablation}.

\subsection{Semantic score trajectory readout}
\label{sec:trajectory}

The EGR restoration process itself provides additional class-discriminative information through the induced score changes.
To exploit this information, we introduce
Semantic Score Trajectory Readout (SSTR).
We define
the restoration-induced class-score
displacement as
\begin{equation}
\Delta_c(x)
=
S_c(x_{E})-S_c(x),
\label{eq:trajectory_delta}
\end{equation}
where $S_c(\cdot)$ is the CLIP
class score defined in
Eq.~\eqref{eq:clip_prediction}.
SSTR extrapolates this displacement beyond the restored endpoint to obtain the final classification score:
\begin{equation}
R_c(x)
=
S_c(x_{E})
+
\lambda\Delta_c(x),
\label{eq:trajectory_general}
\end{equation}
where $\lambda$ controls the
extrapolation strength.
This operation refines the final prediction without further modifying the image.

Combining OEBD, EGR, and SSTR, the
final zero-shot classification
rule is
\begin{equation}
\hat{y}(x)
=
\begin{cases}
\displaystyle
\arg\max_c S_c(x),
&
B(x)>\tau,
\\[6pt]
\displaystyle
\arg\max_c R_c(x),
&
B(x)\leq\tau.
\end{cases}
\label{eq:full_method}
\end{equation}

\begin{table*}[t]
\centering
\caption{
Clean (Acc.) and adversarial (Rob.) accuracy (\%) on
fine-grained classification datasets with pre-trained
CLIP ViT-B/32 under non-adaptive PGD-100
($\epsilon=4/255$).
The best clean accuracies are \textbf{bolded}, and
the best robustness results are
\textcolor{magenta}{\textbf{highlighted}}.
}
\label{tab:main_results}
\setlength{\tabcolsep}{3.5pt}
\renewcommand{\arraystretch}{1}

\resizebox{\textwidth}{!}{
\begin{tabular}{l|cc|cc|cc|cc|cc|cc|cc|cc|cc}
\toprule

\multirow{2}{*}{\textbf{Method}}
& \multicolumn{2}{c|}{\textbf{Caltech101}}
& \multicolumn{2}{c|}{\textbf{Pets}}
& \multicolumn{2}{c|}{\textbf{Cars}}
& \multicolumn{2}{c|}{\textbf{Flower102}}
& \multicolumn{2}{c|}{\textbf{Aircraft}}
& \multicolumn{2}{c|}{\textbf{DTD}}
& \multicolumn{2}{c|}{\textbf{EuroSAT}}
& \multicolumn{2}{c|}{\textbf{UCF101}}
& \multicolumn{2}{c}{\textbf{Avg.}}
\\

& Acc. & \cellcolor{gray!15}Rob.
& Acc. & \cellcolor{gray!15}Rob.
& Acc. & \cellcolor{gray!15}Rob.
& Acc. & \cellcolor{gray!15}Rob.
& Acc. & \cellcolor{gray!15}Rob.
& Acc. & \cellcolor{gray!15}Rob.
& Acc. & \cellcolor{gray!15}Rob.
& Acc. & \cellcolor{gray!15}Rob.
& Acc. & \cellcolor{gray!15}Rob.
\\

\midrule

CLIP {(ICML 2021)}
& 91.4 & \cellcolor{gray!15}0.2
& 85.1 & \cellcolor{gray!15}0.0
& 60.1 & \cellcolor{gray!15}0.0
& 64.0 & \cellcolor{gray!15}0.0
& 18.1 & \cellcolor{gray!15}0.0
& 43.0 & \cellcolor{gray!15}0.0
& 35.8 & \cellcolor{gray!15}0.0
& 61.6 & \cellcolor{gray!15}0.0
& 57.4 & \cellcolor{gray!15}0.0
\\

TTC { (CVPR 2025)}
& 86.5 & \cellcolor{gray!15}22.7
& 83.5 & \cellcolor{gray!15}11.8
& 48.1 & \cellcolor{gray!15}2.3
& 64.3 & \cellcolor{gray!15}3.2
& 18.2 & \cellcolor{gray!15}1.0
& 37.3 & \cellcolor{gray!15}4.7
& 53.0 & \cellcolor{gray!15}3.0
& 62.6 & \cellcolor{gray!15}6.1
& 56.7 & \cellcolor{gray!15}6.8
\\

MTA {(CVPR 2024)}
& \textbf{92.0} & \cellcolor{gray!15}76.3
& 86.3 & \cellcolor{gray!15}53.6
& 63.4 & \cellcolor{gray!15}26.4
& 64.4 & \cellcolor{gray!15}36.5
& \textbf{20.2} & \cellcolor{gray!15}8.2
& 43.8 & \cellcolor{gray!15}28.8
& 34.6 & \cellcolor{gray!15}11.3
& 63.3 & \cellcolor{gray!15}39.1
& 58.3 & \cellcolor{gray!15}35.0
\\

R-TPT {(CVPR 2025)}
& 90.6 & \cellcolor{gray!15}76.4
& 84.5 & \cellcolor{gray!15}55.8
& 63.1 & \cellcolor{gray!15}28.4
& 62.6 & \cellcolor{gray!15}37.6
& 19.1 & \cellcolor{gray!15}9.2
& 42.1 & \cellcolor{gray!15}29.1
& 32.0 & \cellcolor{gray!15}5.1
& 62.8 & \cellcolor{gray!15}41.0
& 57.3 & \cellcolor{gray!15}35.3
\\

AAFM {(IEEE TIP 2026)}
& 83.0 & \cellcolor{gray!15}93.2
& 63.4 & \cellcolor{gray!15}89.2
& 36.5 & \cellcolor{gray!15}59.0
& 33.1 & \cellcolor{gray!15}64.8
& 9.9 & \cellcolor{gray!15}25.9
& 21.1 & \cellcolor{gray!15}39.9
& 12.6 & \cellcolor{gray!15}45.8
& 41.5 & \cellcolor{gray!15}63.9
& 37.6 & \cellcolor{gray!15}60.2
\\

A-TPT {(ICML 2026)}
& \textbf{92.0} & \cellcolor{gray!15}79.8
& \textbf{87.3} & \cellcolor{gray!15}66.4
& \textbf{63.8} & \cellcolor{gray!15}31.8
& \textbf{64.5} & \cellcolor{gray!15}43.2
& 17.5 & \cellcolor{gray!15}10.4
& \textbf{44.0} & \cellcolor{gray!15}31.1
& 35.9 & \cellcolor{gray!15}12.7
& \textbf{63.4} & \cellcolor{gray!15}46.9
& \textbf{58.6} & \cellcolor{gray!15}40.3
\\

MAC {(CVPR 2026)}
& 90.9 & \cellcolor{gray!15}80.6
& 85.2 & \cellcolor{gray!15}68.0
& 58.4 & \cellcolor{gray!15}38.2
& 62.8 & \cellcolor{gray!15}45.6
& 18.2 & \cellcolor{gray!15}15.5
& 41.7 & \cellcolor{gray!15}32.9
& 29.4 & \cellcolor{gray!15}11.4
& 62.3 & \cellcolor{gray!15}48.2
& 56.1 & \cellcolor{gray!15}42.6
\\

TTP {(CVPR 2026)}
& 90.9 & \cellcolor{gray!15}81.8
& 84.7 & \cellcolor{gray!15}61.0
& 59.8 & \cellcolor{gray!15}29.8
& 63.6 & \cellcolor{gray!15}42.0
& 18.0 & \cellcolor{gray!15}10.3
& 42.8 & \cellcolor{gray!15}32.2
& 35.6 & \cellcolor{gray!15}14.1
& 61.3 & \cellcolor{gray!15}46.6
& 57.1 & \cellcolor{gray!15}39.7
\\

\midrule

\textbf{Ours}
& 91.3 & \cellcolor{gray!15}\textcolor{magenta}{\textbf{95.0}}
& 82.5 & \cellcolor{gray!15}\textcolor{magenta}{\textbf{92.2}}
& 60.0 & \cellcolor{gray!15}\textcolor{magenta}{\textbf{82.7}}
& 63.7 & \cellcolor{gray!15}\textcolor{magenta}{\textbf{84.2}}
& 18.0 & \cellcolor{gray!15}\textcolor{magenta}{\textbf{58.1}}
& 41.6 & \cellcolor{gray!15}\textcolor{magenta}{\textbf{80.4}}
& 35.8 & \cellcolor{gray!15}\textcolor{magenta}{\textbf{88.9}}
& 61.6 & \cellcolor{gray!15}\textcolor{magenta}{\textbf{90.3}}
& 56.8 & \cellcolor{gray!15}\textcolor{magenta}{\textbf{84.0}}
\\

\bottomrule
\end{tabular}
}

\end{table*}

\section{Experiments}

\subsection{Experimental setup}

\noindent\textbf{Datasets and backbones.}
To evaluate our proposed test-time defense
method for VLMs, we conduct
experiments on eight fine-grained classification datasets:
Caltech101~\cite{fei-fei2004learning},
OxfordPets~\cite{parkhi2012cats}, StanfordCars~\cite{krause20133d},
Flower102~\cite{nilsback2008automated},
FGVC-Aircraft~\cite{maji2013fine},
DTD~\cite{cimpoi2014describing},
EuroSAT~\cite{helber2019eurosat}, and
UCF101~\cite{soomro2012ucf101}. We employ three pretrained OpenAI CLIP backbones,
ViT-B/32, ViT-B/16, and ViT-L/14,
to evaluate the effectiveness of OERG across
different model architectures.

\textbf{Implementation details.}
Our main comparison follows the standard
$\ell_\infty$ PGD-100 setting, as reported
in Tables~\ref{tab:main_results}-
\ref{tab:main_results_l14}, with a perturbation
budget of $\epsilon=4/255$ and a step size
of $1/255$.
For each input, we use a pair of symmetric
random probes, $x+\delta$ and $x-\delta$,
with a perturbation magnitude of
$\epsilon_p=1/255$, yielding two perturbed
views per input.
The detection threshold is fixed for each backbone
and shared across all eight datasets:
$\tau=0.3$ for ViT-B/32, $\tau=0.5$ for ViT-B/16,
and $\tau=0.6$ for ViT-L/14.
Inputs satisfying $B(x)\leq\tau$ receive a single
positive $E_v$ gradient-sign update with
$\alpha=9/255$, followed by trajectory readout
with $\lambda=1$.
All defense hyperparameters remain fixed within
each backbone. All experiments are conducted on A40 GPUs.

\textbf{Comparison with state-of-the-art methods.}
To assess adversarial robustness, we follow the
evaluation protocol of TTP~\cite{li2026ttp}.
We compare OERG against TTP~\cite{li2026ttp}
and other representative test-time defenses,
including TTC~\cite{xing2025ttc},
MTA~\cite{zanella2024mta},
R-TPT~\cite{sheng2025rtpt},
AAFM~\cite{tong2026aom},
A-TPT~\cite{hai2026atpt},
MAC~\cite{kim2026mac}. Baseline results are primarily taken from the original papers whenever available; otherwise, we reproduce the corresponding methods using their official implementations. All methods are evaluated under the same experimental settings.

\begin{table*}[!t]
\centering
\caption{
Clean (Acc.) and adversarial (Rob.) accuracy (\%) on
fine-grained classification datasets with pre-trained
CLIP ViT-B/16 under non-adaptive PGD-100
($\epsilon=4/255$).
The best clean accuracies are \textbf{bolded}, and
the best robustness results are
\textcolor{magenta}{\textbf{highlighted}}.
}
\label{tab:main_results_b16}
\setlength{\tabcolsep}{3.5pt}
\renewcommand{\arraystretch}{1}

\resizebox{\textwidth}{!}{
\begin{tabular}{l|cc|cc|cc|cc|cc|cc|cc|cc|cc}
\toprule

\multirow{2}{*}{\textbf{Method}}
& \multicolumn{2}{c|}{\textbf{Caltech101}}
& \multicolumn{2}{c|}{\textbf{Pets}}
& \multicolumn{2}{c|}{\textbf{Cars}}
& \multicolumn{2}{c|}{\textbf{Flower102}}
& \multicolumn{2}{c|}{\textbf{Aircraft}}
& \multicolumn{2}{c|}{\textbf{DTD}}
& \multicolumn{2}{c|}{\textbf{EuroSAT}}
& \multicolumn{2}{c|}{\textbf{UCF101}}
& \multicolumn{2}{c}{\textbf{Avg.}}
\\

& Acc. & \cellcolor{gray!15}Rob.
& Acc. & \cellcolor{gray!15}Rob.
& Acc. & \cellcolor{gray!15}Rob.
& Acc. & \cellcolor{gray!15}Rob.
& Acc. & \cellcolor{gray!15}Rob.
& Acc. & \cellcolor{gray!15}Rob.
& Acc. & \cellcolor{gray!15}Rob.
& Acc. & \cellcolor{gray!15}Rob.
& Acc. & \cellcolor{gray!15}Rob.
\\

\midrule

CLIP (ICML 2021)
& 94.0 & \cellcolor{gray!15}0.0
& 88.3 & \cellcolor{gray!15}0.0
& 65.5 & \cellcolor{gray!15}0.0
& 67.4 & \cellcolor{gray!15}0.0
& 23.9 & \cellcolor{gray!15}0.0
& 44.4 & \cellcolor{gray!15}0.0
& 42.2 & \cellcolor{gray!15}0.0
& 65.2 & \cellcolor{gray!15}0.0
& 61.4 & \cellcolor{gray!15}0.0
\\

TTC (CVPR 2025)
& 87.6 & \cellcolor{gray!15}8.4
& 82.3 & \cellcolor{gray!15}10.4
& 55.0 & \cellcolor{gray!15}2.9
& 69.0 & \cellcolor{gray!15}7.4
& 23.3 & \cellcolor{gray!15}0.5
& 41.0 & \cellcolor{gray!15}4.5
& \textbf{47.4} & \cellcolor{gray!15}0.4
& 65.8 & \cellcolor{gray!15}1.6
& 58.9 & \cellcolor{gray!15}4.5
\\

MTA (CVPR 2024)
& 94.3 & \cellcolor{gray!15}72.1
& 88.0 & \cellcolor{gray!15}51.8
& 67.7 & \cellcolor{gray!15}18.5
& 67.4 & \cellcolor{gray!15}27.9
& \textbf{25.0} & \cellcolor{gray!15}4.3
& 46.5 & \cellcolor{gray!15}16.2
& 42.5 & \cellcolor{gray!15}1.2
& 67.5 & \cellcolor{gray!15}27.5
& 62.3 & \cellcolor{gray!15}27.4
\\

R-TPT (CVPR 2025)
& 93.7 & \cellcolor{gray!15}82.0
& 87.2 & \cellcolor{gray!15}60.2
& 67.0 & \cellcolor{gray!15}34.7
& 68.7 & \cellcolor{gray!15}44.6
& 23.9 & \cellcolor{gray!15}13.2
& 46.4 & \cellcolor{gray!15}32.8
& 34.7 & \cellcolor{gray!15}8.5
& 67.2 & \cellcolor{gray!15}43.2
& 61.1 & \cellcolor{gray!15}39.9
\\

AAFM (IEEE TIP 2026)
& 82.8 & \cellcolor{gray!15}96.1
& 65.2 & \cellcolor{gray!15}91.3
& 41.8 & \cellcolor{gray!15}75.6
& 39.0 & \cellcolor{gray!15}74.1
& 11.0 & \cellcolor{gray!15}41.3
& 19.6 & \cellcolor{gray!15}47.6
& 7.5 & \cellcolor{gray!15}56.8
& 41.6 & \cellcolor{gray!15}75.3
& 38.6 & \cellcolor{gray!15}69.8
\\

A-TPT (ICML 2026)
& \textbf{94.6} & \cellcolor{gray!15}85.6
& \textbf{89.5} & \cellcolor{gray!15}70.5
& \textbf{67.9} & \cellcolor{gray!15}39.2
& \textbf{70.1} & \cellcolor{gray!15}52.6
& 22.5 & \cellcolor{gray!15}15.1
& \textbf{48.0} & \cellcolor{gray!15}37.8
& 42.2 & \cellcolor{gray!15}13.1
& \textbf{68.9} & \cellcolor{gray!15}51.7
& \textbf{63.0} & \cellcolor{gray!15}45.7
\\

MAC (CVPR 2026)
& -- & \cellcolor{gray!15}--
& -- & \cellcolor{gray!15}--
& -- & \cellcolor{gray!15}--
& -- & \cellcolor{gray!15}--
& -- & \cellcolor{gray!15}--
& -- & \cellcolor{gray!15}--
& -- & \cellcolor{gray!15}--
& -- & \cellcolor{gray!15}--
& 62.3 & \cellcolor{gray!15}58.6
\\

TTP (CVPR 2026)
& 93.5 & \cellcolor{gray!15}82.3
& 88.3 & \cellcolor{gray!15}64.7
& 65.4 & \cellcolor{gray!15}37.4
& 67.3 & \cellcolor{gray!15}47.2
& 23.9 & \cellcolor{gray!15}14.8
& 44.1 & \cellcolor{gray!15}36.0
& 42.0 & \cellcolor{gray!15}14.5
& 65.0 & \cellcolor{gray!15}47.2
& 61.2 & \cellcolor{gray!15}42.9
\\

\midrule

\textbf{Ours}
& 93.3 & \cellcolor{gray!15}\textcolor{magenta}{\textbf{97.5}}
& 85.6 & \cellcolor{gray!15}\textcolor{magenta}{\textbf{95.8}}
& 65.4 & \cellcolor{gray!15}\textcolor{magenta}{\textbf{91.7}}
& 67.4 & \cellcolor{gray!15}\textcolor{magenta}{\textbf{94.2}}
& 23.6 & \cellcolor{gray!15}\textcolor{magenta}{\textbf{69.6}}
& 43.1 & \cellcolor{gray!15}\textcolor{magenta}{\textbf{92.9}}
& 42.2 & \cellcolor{gray!15}\textcolor{magenta}{\textbf{97.2}}
& 65.2 & \cellcolor{gray!15}\textcolor{magenta}{\textbf{97.3}}
& 60.7 & \cellcolor{gray!15}\textcolor{magenta}{\textbf{92.0}}
\\

\bottomrule
\end{tabular}
}

\end{table*}

\begin{table*}[t]
\centering
\caption{
Clean (Acc.) and adversarial (Rob.) accuracy (\%) on
fine-grained classification datasets with pre-trained
CLIP ViT-L/14 under non-adaptive PGD-100
($\epsilon=4/255$).
The best clean accuracies are \textbf{bolded}, and
the best robustness results are
\textcolor{magenta}{\textbf{highlighted}}.
}
\label{tab:main_results_l14}

\setlength{\tabcolsep}{3.5pt}
\renewcommand{\arraystretch}{1}

\resizebox{\textwidth}{!}{
\begin{tabular}{l|cc|cc|cc|cc|cc|cc|cc|cc|cc}
\toprule

\multirow{2}{*}{\textbf{Method}}
& \multicolumn{2}{c|}{\textbf{Caltech101}}
& \multicolumn{2}{c|}{\textbf{Pets}}
& \multicolumn{2}{c|}{\textbf{Cars}}
& \multicolumn{2}{c|}{\textbf{Flower102}}
& \multicolumn{2}{c|}{\textbf{Aircraft}}
& \multicolumn{2}{c|}{\textbf{DTD}}
& \multicolumn{2}{c|}{\textbf{EuroSAT}}
& \multicolumn{2}{c|}{\textbf{UCF101}}
& \multicolumn{2}{c}{\textbf{Avg.}}
\\

& Acc. & \cellcolor{gray!15}Rob.
& Acc. & \cellcolor{gray!15}Rob.
& Acc. & \cellcolor{gray!15}Rob.
& Acc. & \cellcolor{gray!15}Rob.
& Acc. & \cellcolor{gray!15}Rob.
& Acc. & \cellcolor{gray!15}Rob.
& Acc. & \cellcolor{gray!15}Rob.
& Acc. & \cellcolor{gray!15}Rob.
& Acc. & \cellcolor{gray!15}Rob.
\\

\midrule

CLIP (ICML 2021)
& 95.2 & \cellcolor{gray!15}0.1
& 93.1 & \cellcolor{gray!15}0.0
& 76.8 & \cellcolor{gray!15}0.0
& 76.2 & \cellcolor{gray!15}0.0
& 30.0 & \cellcolor{gray!15}0.0
& 52.4 & \cellcolor{gray!15}0.0
& 55.1 & \cellcolor{gray!15}0.0
& 73.7 & \cellcolor{gray!15}0.0
& \textbf{69.1} & \cellcolor{gray!15}0.0
\\

TTC (CVPR 2025)
& 88.7 & \cellcolor{gray!15}7.7
& 92.2 & \cellcolor{gray!15}7.6
& 67.8 & \cellcolor{gray!15}2.2
& 76.5 & \cellcolor{gray!15}7.5
& 31.7 & \cellcolor{gray!15}0.5
& 49.7 & \cellcolor{gray!15}6.2
& \textbf{64.1} & \cellcolor{gray!15}0.2
& \textbf{75.0} & \cellcolor{gray!15}2.2
& 68.2 & \cellcolor{gray!15}4.3
\\

MTA (CVPR 2024)
& \textbf{95.8} & \cellcolor{gray!15}83.1
& \textbf{93.7} & \cellcolor{gray!15}64.9
& \textbf{78.4} & \cellcolor{gray!15}36.6
& 76.1 & \cellcolor{gray!15}44.2
& 32.7 & \cellcolor{gray!15}8.0
& 53.4 & \cellcolor{gray!15}27.2
& 47.8 & \cellcolor{gray!15}7.5
& 74.7 & \cellcolor{gray!15}47.5
& \textbf{69.1} & \cellcolor{gray!15}39.9
\\

R-TPT (CVPR 2025)
& 95.7 & \cellcolor{gray!15}88.2
& \textbf{93.7} & \cellcolor{gray!15}72.9
& 77.2 & \cellcolor{gray!15}49.1
& 76.2 & \cellcolor{gray!15}55.6
& 31.7 & \cellcolor{gray!15}17.2
& \textbf{54.0} & \cellcolor{gray!15}38.0
& 44.3 & \cellcolor{gray!15}20.4
& 74.3 & \cellcolor{gray!15}55.6
& 68.4 & \cellcolor{gray!15}49.6
\\

AAFM (IEEE TIP 2026)
& 90.4 & \cellcolor{gray!15}98.5
& 80.3 & \cellcolor{gray!15}98.4
& 51.5 & \cellcolor{gray!15}84.5
& 56.3 & \cellcolor{gray!15}82.7
& 17.9 & \cellcolor{gray!15}50.0
& 23.0 & \cellcolor{gray!15}50.5
& 16.1 & \cellcolor{gray!15}48.4
& 55.8 & \cellcolor{gray!15}80.7
& 48.9 & \cellcolor{gray!15}74.2
\\

A-TPT (ICML 2026)
& \textbf{95.8} & \cellcolor{gray!15}90.5
& \textbf{93.7} & \cellcolor{gray!15}77.1
& 76.6 & \cellcolor{gray!15}53.0
& \textbf{76.7} & \cellcolor{gray!15}60.3
& \textbf{33.4} & \cellcolor{gray!15}20.7
& 52.9 & \cellcolor{gray!15}41.3
& 44.6 & \cellcolor{gray!15}24.4
& 74.4 & \cellcolor{gray!15}59.7
& 68.5 & \cellcolor{gray!15}53.4
\\

MAC (CVPR 2026)
& 94.1 & \cellcolor{gray!15}92.7
& 93.6 & \cellcolor{gray!15}87.0
& 74.6 & \cellcolor{gray!15}69.8
& 75.0 & \cellcolor{gray!15}70.4
& 28.0 & \cellcolor{gray!15}31.3
& 52.1 & \cellcolor{gray!15}45.3
& 47.5 & \cellcolor{gray!15}25.6
& 73.1 & \cellcolor{gray!15}68.7
& 67.3 & \cellcolor{gray!15}61.4
\\

TTP (CVPR 2026)
& 95.1 & \cellcolor{gray!15}88.6
& 93.1 & \cellcolor{gray!15}76.3
& 76.8 & \cellcolor{gray!15}51.1
& 76.1 & \cellcolor{gray!15}58.7
& 29.2 & \cellcolor{gray!15}17.7
& 52.3 & \cellcolor{gray!15}41.3
& 55.0 & \cellcolor{gray!15}21.6
& 73.6 & \cellcolor{gray!15}57.4
& 68.9 & \cellcolor{gray!15}51.6
\\

\midrule

\textbf{Ours}
& 95.2 & \cellcolor{gray!15}\textcolor{magenta}{\textbf{97.7}}
& 91.3 & \cellcolor{gray!15}\textcolor{magenta}{\textbf{99.4}}
& 76.8 & \cellcolor{gray!15}\textcolor{magenta}{\textbf{94.3}}
& 76.1 & \cellcolor{gray!15}\textcolor{magenta}{\textbf{97.4}}
& 29.9 & \cellcolor{gray!15}\textcolor{magenta}{\textbf{76.3}}
& 50.1 & \cellcolor{gray!15}\textcolor{magenta}{\textbf{94.4}}
& 55.1 & \cellcolor{gray!15}\textcolor{magenta}{\textbf{85.5}}
& 73.7 & \cellcolor{gray!15}\textcolor{magenta}{\textbf{96.5}}
& 68.5 & \cellcolor{gray!15}\textcolor{magenta}{\textbf{92.7}}
\\

\bottomrule
\end{tabular}
}

\end{table*}

\subsection{Experimental results}

\paragraph{Adversarial robustness.}
We evaluate OERG on eight fine-grained classification
datasets under non-adaptive PGD-100 attacks.
As shown in Tables~\ref{tab:main_results}-\ref{tab:main_results_l14}, OERG achieves the highest average robust accuracy among the compared methods across all three CLIP backbones, reaching 84.0\%, 92.0\%, and 92.7\% on ViT-B/32, ViT-B/16, and ViT-L/14, respectively. Notably, OERG surpasses TTP by 44.3, 49.1, and 41.1 percentage points in average robust accuracy on the three backbones, respectively. These results demonstrate the effectiveness of OERG in improving adversarial robustness across different CLIP architectures.

\textbf{Inference efficiency.}
OERG requires 65.37 ms per adversarial image, as reported in Tab.~\ref{tab:inference_time}. Although 17.47 ms slower than AAFM (47.90 ms), OERG achieves the highest robust accuracy among the compared methods while maintaining lower inference latency than all the remaining methods. In particular, OERG runs approximately 10.3 times faster than TTP (670.45 ms). 
These results demonstrate that OERG achieves
strong adversarial robustness while maintaining
efficient inference without extensive view augmentation.

\begin{table}[t]
\centering
\small
\caption{
Average adversarial inference time (ms) and robust
accuracy (\%) on DTD using CLIP ViT-B/32 with an
NVIDIA A40 GPU.
}
\label{tab:inference_time}
\setlength{\tabcolsep}{12pt}
\renewcommand{\arraystretch}{1}

\begin{tabular}{lcc}
\toprule
\textbf{Method}
& \textbf{Time (ms)}
& \textbf{Rob. (\%)} \\
\midrule
CLIP   & 4.37    & 0.00 \\
TTC    & 75.20   & 4.70 \\
MTA    & 134.16  & 28.80 \\
R-TPT  & 906.00  & 29.10 \\
AAFM   & 47.90   & 39.90 \\
A-TPT  & 2741.80 & 31.10 \\
MAC    & 142.90  & 32.90 \\
TTP    & 670.45  & 32.20 \\
\midrule
\textbf{Ours}
       & 65.37  & \textbf{80.40} \\
\bottomrule
\end{tabular}

\end{table}

\textbf{Robustness under different attacks.}
\label{sec:attack_generalization}
To further evaluate OERG beyond the main
PGD-100 setting, we conduct experiments
using DI$^2$-FGSM~\cite{Xie_2019_CVPR}, AutoAttack~\cite{croce2020reliable}, CW~\cite{carlini2017towards},
and FGSM~\cite{goodfellow2015explaining} on Flower102 and DTD.
These attacks employ different perturbation
strategies and optimization objectives,
providing a broader evaluation of OERG
under diverse adversarial attacks.
As shown in Tab.~\ref{tab:five_attacks},
OERG achieves the highest robust accuracy
under DI$^2$-FGSM, AutoAttack, and FGSM on both datasets.
Although TTP outperforms OERG under CW,
OERG achieves higher average robust accuracy
across the four attack settings,
reaching 56.2\% and 44.4\% on Flower102
and DTD, respectively.
These results exceed TTP by 18.2 and 16.9
percentage points, demonstrating the
effectiveness of OERG across different
attack strategies.

The relatively lower performance of OERG
under CW may be associated with
differences in their perturbation patterns
and optimization objectives.
Unlike the $\ell_\infty$-based attacks,
CW are evaluated in the $\ell_2$
setting, which may produce different
local feature responses.
Such differences could reduce the sensitivity
of the odd-even balance detector,
causing some adversarial samples to bypass
the subsequent $E_v$-guided restoration.
These observations suggest that the
effectiveness of local response-based
detection can vary across attack types,
indicating a potential limitation of
the current probing strategy.

\begin{table}[t]
\centering
\small
\caption{
Robust accuracy (\%) under DI$^2$-FGSM (DI$^2$), AutoAttack (AA, including only APGD-CE and APGD-DLR), CW, and FGSM attacks on Flower102 and DTD datasets.
The best results are highlighted in bold.
}
\label{tab:five_attacks}
\setlength{\tabcolsep}{4pt}
\renewcommand{\arraystretch}{1}

{
\begin{tabular}{llcccc}
\toprule
\textbf{Dataset}
& \textbf{Attack}
& \textbf{CLIP}
& \textbf{R-TPT}
& \textbf{TTP}
& \textbf{Ours} \\
\midrule

\multirow{5}{*}{Flower102}
& DI$^2$
& 0.0 & 13.5 & 7.8
& \textbf{76.1} \\

& AA
& 0.0 & 38.2 & 38.2
& \textbf{59.8} \\

& CW
& 0.8 & 51.6
& \textbf{54.1} & 32.5 \\

& FGSM
& 4.8 & 49.2 & 51.8
& \textbf{56.5} \\

& \textbf{Avg.}
& 1.4 & 38.1 & 38.0
& \textbf{56.2} \\

\midrule

\multirow{5}{*}{DTD}
& DI$^2$
& 0.3 & 17.3 & 9.2
& \textbf{73.1} \\

& AA
& 0.0 & 29.1 & 24.9
& \textbf{38.2} \\

& CW
& 2.3 & 34.2
& \textbf{38.9} & 24.9 \\

& FGSM
& 13.4 & 32.5 & 37.1
& \textbf{41.2} \\

& \textbf{Avg.}
& 4.0 & 28.3 & 27.5
& \textbf{44.4} \\

\bottomrule
\end{tabular}
}

\end{table}

\subsection{Ablation study}
\label{sec:ablation}
We conduct ablation experiments on eight
zero-shot classification datasets using CLIP
ViT-B/32 to evaluate the contribution of
each component of OERG, as shown in Tab.~\ref{tab:ablation}.
Applying EGR alone (M1) increases average
robust accuracy from 0.0\% to 29.9\%,
but reduces clean accuracy from 57.4\%
to 47.5\%.
Introducing OEBD (M2) restores clean
accuracy to 57.2\%, while maintaining
a comparable robust accuracy of 29.7\%.
Further incorporating SSTR (Full) increases
robust accuracy from 29.7\% to 84.0\%.
Without OEBD (M3), robust accuracy reaches 84.6\%,
but clean accuracy drops substantially to 29.6\%.
These results demonstrate the complementary
contributions of the three components and
the effectiveness of the complete OERG framework.

\begin{table}[t]
\centering
\small
\caption{
Component ablation on CLIP ViT-B/32 under PGD-100, averaged over eight datasets.
}
\label{tab:ablation}

\begingroup
\normalsize
\setlength{\tabcolsep}{6pt}
\renewcommand{\arraystretch}{1.0}

\begin{tabular}{lccc|cc}
\toprule
\textbf{Method}
& \textbf{Gate}
& $\mathbf{E_v}$
& \textbf{Traj.}
& \textbf{Clean}
& \textbf{Robust} \\
\midrule

CLIP
& $\times$
& $\times$
& $\times$
& \textbf{57.4}
& 0.0 \\

M1
& $\times$
& $\checkmark$
& $\times$
& 47.5
& 29.9 \\

M2
& $\checkmark$
& $\checkmark$
& $\times$
& 57.2
& 29.7 \\

M3
& $\times$
& $\checkmark$
& $\checkmark$
& 29.6
& \textbf{84.6} \\

\midrule

\textbf{Full}
& $\checkmark$
& $\checkmark$
& $\checkmark$
& 56.8
& 84.0 \\

\bottomrule
\end{tabular}

\endgroup
\end{table}

\subsection{Geometric analysis of local responses}
\label{sec:detector_analysis}

\begin{table}[t]
\centering
\small
\caption{
Local response magnitude and alignment on
Caltech101 using CLIP ViT-B/32 under PGD-100.
Each group contains 2,465 samples.
$C_{\mathrm{align}}$ denotes the cosine
similarity between the two projected
probe displacements.
}
\label{tab:response_geometry}
\setlength{\tabcolsep}{16pt}
\renewcommand{\arraystretch}{1}

\begin{tabular}{lcc}
\toprule
\textbf{Metric}
& \textbf{Clean}
& \textbf{Adv} \\
\midrule

$E_u$
& 0.001034 & 0.000506 \\

$E_v$
& 0.025266 & 0.000053 \\

$B$
& 0.961 & 0.095 \\

$C_{\mathrm{align}}$
& $+0.830$ & $-0.811$ \\

\bottomrule
\end{tabular}

\end{table}

We first investigate how adversarial perturbations
affect the local response geometry on Caltech101 using CLIP ViT-B/32
under PGD-100 attacks.
As shown in Tab.~\ref{tab:response_geometry},
both odd- and even-response energies decrease
under adversarial perturbations.
However, $E_v$ exhibits a substantially
stronger reduction than $E_u$, decreasing
by approximately 99.8\%, compared with
51.1\% for $E_u$.
Correspondingly, the average odd-even balance score $B$ decreases from 0.961 for clean samples to 0.095 for adversarial samples.

To further investigate this phenomenon,
we examine the alignment between the two
projected probe displacements.
Clean samples exhibit positive alignment,
with $C_{\mathrm{align}}=0.830$, whereas
adversarial samples show strong anti-alignment,
with $C_{\mathrm{align}}=-0.811$.
Since the even response is formed by averaging
the two displacements, their anti-alignment
promotes mutual cancellation.
In contrast, the odd response is formed
from their difference and is less affected
by such cancellation.
This geometric behavior helps explain
the disproportionately stronger suppression
of even-response energy under adversarial
perturbations.

\begin{figure}[t]
\centering
\includegraphics[width=\linewidth]
{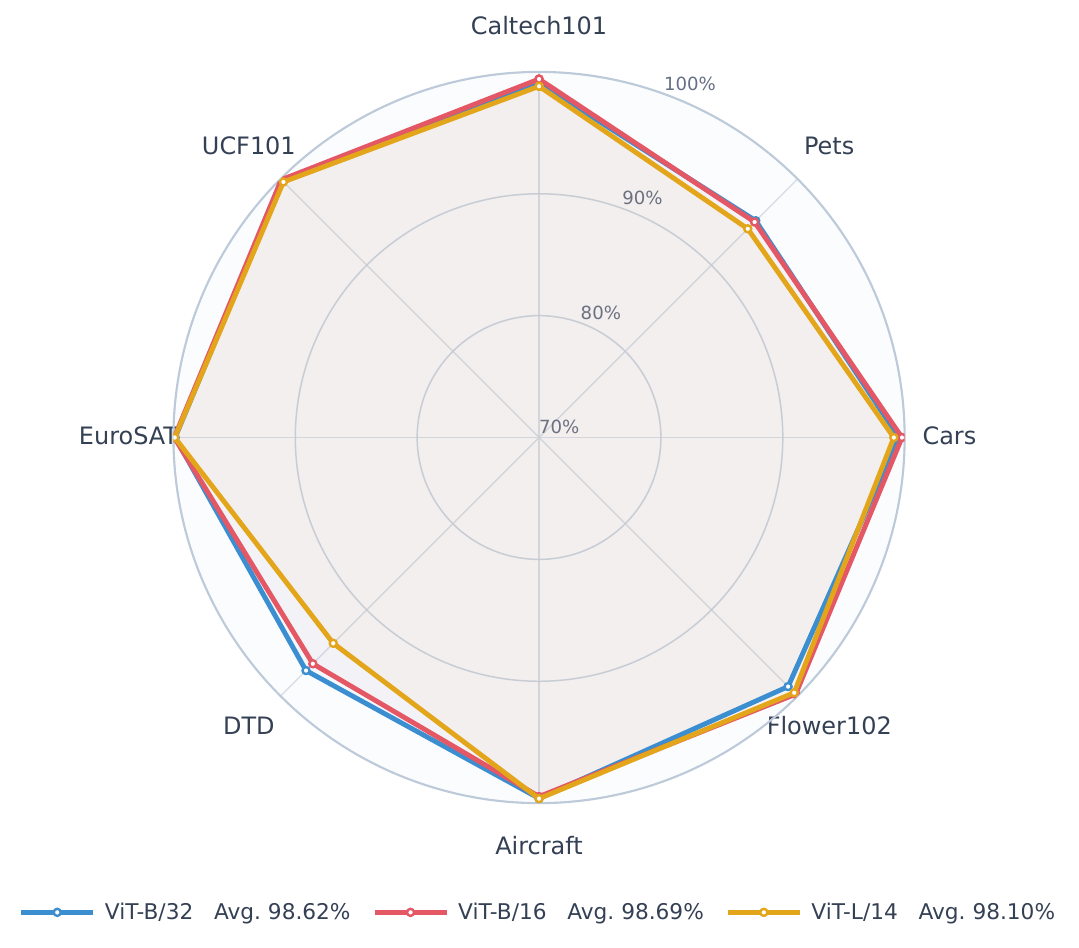}
\caption{
Comparison of detection accuracies of OEBD across eight datasets using three
CLIP backbones (ViT-B/32, ViT-B/16, and
ViT-L/14) under PGD-100 attacks.
Each axis represents a dataset, and each
polygon shows the detection performance
of a backbone.
}
\label{fig:radar}
\end{figure}

Fig.~\ref{fig:radar} summarizes the detection
performance of OEBD across eight datasets and
three CLIP backbones under PGD-100 attacks.
The average detection accuracies across
the eight datasets are 98.62\%, 98.69\%, and
98.10\% for ViT-B/32, ViT-B/16, and ViT-L/14,
respectively.
These results validate the effectiveness of
the odd-even response imbalance for
adversarial detection.

\begin{table}[t]
\centering
\small
\caption{
Ablation study on restoration directions
using CLIP ViT-B/32 under PGD-100 attacks
on Caltech101 and OxfordPets.
All directions are evaluated using the
restored endpoint without SSTR.
The best results are highlighted in
\textbf{bold}. $\pm\nabla_x Q$ denotes
$\pm\operatorname{sign}(\nabla_x Q(x))$,
where $Q\in\{E_v,E_u,T,B\}$.
}
\label{tab:direction_ablation}

\setlength{\tabcolsep}{5pt}
\renewcommand{\arraystretch}{1}

\begin{tabular}{lccc}
\toprule
\textbf{Direction}
& \textbf{Caltech101}
& \textbf{OxfordPets}
& \textbf{Avg.} \\
\midrule

Random Sign
& 7.3 & 0.2 & 3.8 \\

\midrule

$+\nabla_x E_v$ (Ours)
& \textbf{70.1}
& \textbf{50.8}
& \textbf{60.5} \\

$-\nabla_x E_v$
& 31.0 & 10.9 & 20.9 \\

\midrule

$+\nabla_x E_u$
& 66.3 & 43.7 & 55.0 \\

$-\nabla_x E_u$
& 49.2 & 24.7 & 36.9 \\

\midrule

$+\nabla_x T$
& 66.9 & 45.2 & 56.0 \\

$-\nabla_x T$
& 47.7 & 23.3 & 35.5 \\

\midrule

$+\nabla_x B$
& 63.7 & 42.1 & 52.9 \\

$-\nabla_x B$
& 50.5 & 25.3 & 37.9 \\

\bottomrule
\end{tabular}

\end{table}

\subsection{Analysis of restoration direction}

To evaluate the effectiveness of the
even-response-guided restoration direction,
we compare eight signed gradient directions
derived from $E_v$, $E_u$, $T=E_u+E_v$,
and $B$, together with a random-sign baseline.
All directions are evaluated using the restored
endpoint without SSTR, allowing us to isolate
the contribution of the restoration direction.
As shown in Tab.~\ref{tab:direction_ablation},
the positive $E_v$ gradient achieves the
highest robust accuracy on both Caltech101
and OxfordPets, reaching 70.1\% and 50.8\%,
respectively.
It achieves higher robust accuracy than all other evaluated directions on both datasets.
These results demonstrate that restoration
effectiveness depends on the choice of update
direction and support the positive $E_v$
gradient as the restoration direction in EGR.

\subsection{Trajectory mechanism analysis}
\label{sec:trajectory_mechanism}

\begin{table}[t]
\centering
\small
\caption{
Robust accuracy (\%) comparison between
TTP+SSTR ($\lambda=1$) and our method
on eight datasets using CLIP ViT-B/32
under PGD-100 attacks .
The best results are highlighted in bold.
}
\label{tab:ttp_sstr_robust}

\setlength{\tabcolsep}{16pt}
\renewcommand{\arraystretch}{1}

\begin{tabular}{l|cc}
\toprule
\textbf{Dataset}
& TTP + SSTR
& \textbf{Ours} \\
\midrule

Caltech101
& 94.5
& \textbf{95.0} \\

Pets
& 88.8
& \textbf{92.2} \\

Cars
& 46.0
& \textbf{82.7} \\

Flower102
& 75.0
& \textbf{84.2} \\

Aircraft
& 34.2
& \textbf{58.1} \\

DTD
& 77.8
& \textbf{80.4} \\

EuroSAT
& \textbf{92.7}
& 88.9 \\

UCF101
& 74.3
& \textbf{90.3} \\

\midrule
\textbf{Avg.}
& 72.9 {\scriptsize (+33.2)}
& \textbf{84.0} {\scriptsize \textbf{(+54.3)}} \\

\bottomrule
\end{tabular}

\end{table}

The component ablation demonstrates that
SSTR substantially improves adversarial
robustness.
To further examine its effectiveness with
different restoration mechanisms, we apply
the same score extrapolation strategy to
TTP and compare TTP+SSTR with OERG.
As shown in Tab.~\ref{tab:ttp_sstr_robust},
incorporating SSTR into TTP increases average
robust accuracy from 39.7\% to 72.9\%,
yielding a gain of 33.2 percentage points.
In contrast, combining SSTR with OEBD and
EGR increases robust accuracy from 29.7\%
to 84.0\%, achieving a larger improvement
of 54.3 percentage points. OERG achieves an average robust accuracy 11.1 percentage points higher than TTP+SSTR. Moreover, under the same SSTR setting,
integrating SSTR with OERG yields a larger
robust accuracy gain by 21.1 percentage
points than integrating SSTR with TTP.
These results suggest that SSTR is more
effective when combined with EGR, indicating
that the restoration-induced score displacements
produced by EGR provide more informative
signals for trajectory-based prediction
refinement.

\section{Conclusion}
This work introduces OERG, an efficient test-time defense that unifies adversarial detection, input restoration, and prediction
refinement through the local odd-even response
geometry of the visual encoder.
A single pair of symmetric probes reveals
a characteristic imbalance between odd and
even feature responses, which is exploited
by OEBD for adversarial detection.
EGR performs a single-step
input correction along the positive gradient-sign
direction of $E_v$, while SSTR extrapolates
restoration-induced class-score displacements
to refine predictions beyond the restored endpoint.
Experiments across eight datasets and three
CLIP backbones demonstrate strong PGD-100
robustness, achieving average robust accuracies
of 84.0\%, 92.0\%, and 92.7\%, respectively,
with only marginal reductions in clean accuracy.
Moreover, OERG achieves lower inference latency than most compared test-time defenses.
Extensive experiments validate the effectiveness of
OERG in achieving strong adversarial robustness with
efficient inference. 
We believe OERG can provide a useful foundation
for future investigations into the intrinsic mechanisms
of adversarial vulnerability and the development
of more effective defenses.

{
\small
\bibliographystyle{ieeenat_fullname}
\bibliography{main}

@String(CVPR   = {CVPR})

@String(ECCV   = {ECCV})

@String(TIP    = {IEEE TIP})

@String(ICLR   = {ICLR})

@String(CVPRW  = {CVPRW})

@String(ICML   = {ICML})

@String(SP     = {IEEE S\&P})

@String(ICCVW  = {ICCVW})

@String(CVPRF  = {CVPRF})

@String(ICVGIP = {ICVGIP})

@String(JSTARS = {IEEE JSTARS})

@inproceedings{radford2021learning,
  author = {Alec Radford and Jong Wook Kim and Chris Hallacy and Aditya Ramesh and Gabriel Goh and Sandhini Agarwal and Girish Sastry and Amanda Askell and Pamela Mishkin and Jack Clark and Gretchen Krueger and Ilya Sutskever},
  title = {Learning Transferable Visual Models From Natural Language Supervision},
  booktitle = ICML,
  volume = {139},
  pages = {8748--8763},
  year = {2021},
}

@inproceedings{schlarmann2023foundation,
  author = {Christian Schlarmann and Matthias Hein},
  title = {On the Adversarial Robustness of Multi-Modal Foundation Models},
  booktitle = ICCVW,
  pages = {3679--3687},
  year = {2023},
  doi = {10.1109/ICCVW60793.2023.00395},
}

@inproceedings{szegedy2014intriguing,
  author = {Christian Szegedy and Wojciech Zaremba and Ilya Sutskever and Joan Bruna and Dumitru Erhan and Ian Goodfellow and Rob Fergus},
  title = {Intriguing Properties of Neural Networks},
  booktitle = ICLR,
  year = {2014},
  doi = {10.48550/arXiv.1312.6199},
}

@inproceedings{goodfellow2015explaining,
  author = {Ian J. Goodfellow and Jonathon Shlens and Christian Szegedy},
  title = {Explaining and Harnessing Adversarial Examples},
  booktitle = ICLR,
  year = {2015},
  doi = {10.48550/arXiv.1412.6572},
}

@inproceedings{madry2018towards,
  author = {Aleksander Madry and Aleksandar Makelov and Ludwig Schmidt and Dimitris Tsipras and Adrian Vladu},
  title = {Towards Deep Learning Models Resistant to Adversarial Attacks},
  booktitle = ICLR,
  year = {2018},
  doi = {10.48550/arXiv.1706.06083},
}

@inproceedings{carlini2017towards,
  author = {Nicholas Carlini and David Wagner},
  title = {Towards Evaluating the Robustness of Neural Networks},
  booktitle = SP,
  pages = {39--57},
  year = {2017},
  doi = {10.1109/SP.2017.49},
}

@inproceedings{croce2020reliable,
  author = {Francesco Croce and Matthias Hein},
  title = {Reliable Evaluation of Adversarial Robustness with an Ensemble of Diverse Parameter-Free Attacks},
  booktitle = ICML,
  volume = {119},
  pages = {2206--2216},
  year = {2020},
}

@inproceedings{andriushchenko2020square,
  author = {Maksym Andriushchenko and Francesco Croce and Nicolas Flammarion and Matthias Hein},
  title = {Square Attack: A Query-Efficient Black-Box Adversarial Attack via Random Search},
  booktitle = ECCV,
  pages = {484--501},
  year = {2020},
  doi = {10.1007/978-3-030-58592-1_29},
}

@inproceedings{mao2023understanding,
  author = {Chengzhi Mao and Scott Geng and Junfeng Yang and Xin Wang and Carl Vondrick},
  title = {Understanding Zero-Shot Adversarial Robustness for Large-Scale Models},
  booktitle = ICLR,
  year = {2023},
}

@inproceedings{wang2024pretrained,
  author = {Sibo Wang and Jie Zhang and Zheng Yuan and Shiguang Shan},
  title = {Pre-trained Model Guided Fine-Tuning for Zero-Shot Adversarial Robustness},
  booktitle = CVPR,
  pages = {24502--24511},
  year = {2024},
  doi = {10.1109/CVPR52733.2024.02313},
}

@inproceedings{schlarmann2024robust,
  author = {Christian Schlarmann and Naman Deep Singh and Francesco Croce and Matthias Hein},
  title = {Robust {CLIP}: Unsupervised Adversarial Fine-Tuning of Vision Embeddings for Robust Large Vision-Language Models},
  booktitle = ICML,
  volume = {235},
  pages = {43685--43704},
  year = {2024},
}

@inproceedings{zanella2024mta,
  author = {Maxime Zanella and {Ben Ayed}, Ismail},
  title = {On the Test-Time Zero-Shot Generalization of Vision-Language Models: Do We Really Need Prompt Learning?},
  booktitle = CVPR,
  pages = {23783--23793},
  year = {2024},
  doi = {10.1109/CVPR52733.2024.02245},
}

@inproceedings{sheng2025rtpt,
  author = {Lijun Sheng and Jian Liang and Zilei Wang and Ran He},
  title = {{R-TPT}: Improving Adversarial Robustness of Vision-Language Models through Test-Time Prompt Tuning},
  booktitle = CVPR,
  pages = {29958--29967},
  year = {2025},
  doi = {10.1109/CVPR52734.2025.02788},
}

@inproceedings{wang2025tapt,
  author = {Xin Wang and Kai Chen and Jiaming Zhang and Jingjing Chen and Xingjun Ma},
  title = {{TAPT}: Test-Time Adversarial Prompt Tuning for Robust Inference in Vision-Language Models},
  booktitle = CVPR,
  pages = {19910--19920},
  year = {2025},
}

@inproceedings{hai2026atpt,
  author = {Jia-Wei Hai and Yijun Wang and Xiu-Shen Wei},
  title = {Towards Fine-Grained Robustness: Attention-Guided Test-Time Prompt Tuning for Vision-Language Models},
  booktitle = ICML,
  volume = {306},
  pages = {39451--39467},
  year = {2026},
}

@inproceedings{xing2025ttc,
  author = {Songlong Xing and Zhengyu Zhao and Nicu Sebe},
  title = {{CLIP} Is Strong Enough to Fight Back: Test-Time Counterattacks towards Zero-Shot Adversarial Robustness of {CLIP}},
  booktitle = CVPR,
  pages = {15172--15182},
  year = {2025},
  doi = {10.1109/CVPR52734.2025.01413},
}

@article{tong2026aom,
  author = {Baoshun Tong and Hanjiang Lai and Yan Pan and Jian Yin and Liang Lin},
  title = {Enhancing Zero-Shot Adversarial Robustness of Vision-Language Models With Training-Free Adaptive Feature Movement},
  journal = TIP,
  volume = {35},
  pages = {5657--5671},
  year = {2026},
  doi = {10.1109/TIP.2026.3695647},
}

@inproceedings{li2026ttp,
  author = {Zhiwei Li and Yitian Pang and Weining Wang and Zhenan Sun and Qi Li},
  title = {{TTP}: Test-Time Padding for Adversarial Detection and Robust Adaptation on Vision-Language Models},
  booktitle = CVPR,
  pages = {1513--1522},
  year = {2026},
}

@inproceedings{kim2026mac,
  author = {Sunoh Kim and Daeho Um},
  title = {When {CLIP} Sees More, It Fights Back Harder: Multi-View Guided Adaptive Counterattacks for Test-Time Adversarial Robustness},
  booktitle = CVPR,
  pages = {15689--15699},
  year = {2026},
}

@inproceedings{liu2026dbd,
author={Liu, Liangsheng and Chen, Si and Wu, Jiamin
  and Feng, Weiwei and Cheng, Zhixin and Yin, Xiaotian
  and Yang, Wenfei and Zhang, Tianzhu},
  title={Adversarial Attacks Already Tell the Answer:
  Directional Bias-Guided Test-Time Defense for
  Vision-Language Models},
  booktitle = ICLR,
  year={2026},
  
}

@inproceedings{moosavi2019curvature,
  author = {Seyed-Mohsen Moosavi-Dezfooli and Alhussein Fawzi and Jonathan Uesato and Pascal Frossard},
  title = {Robustness via Curvature Regularization, and Vice Versa},
  booktitle = CVPR,
  pages = {9078--9086},
  year = {2019},
  doi = {10.1109/CVPR.2019.00929},
}

@inproceedings{brahma2026defendclip,
  author = {Debarshi Brahma and Soma Biswas},
  title = {Defending CLIP via Noise-Induced Feature Dynamics for Training-Free, Zero-Shot Adversarial Robustness},
  booktitle = CVPRF,
  year = {2026},
  doi = {10.1109/CVPRF71909.2026.00067},
}

@misc{malik2026reactclip,
  author = {Hashmat Shadab Malik and Toluwani Aremu and Samuele Poppi and Muzammal Naseer and Salman Khan},
  title = {ReACT-CLIP: Response-Aware Test-Time Defense for Vision-Language Models},
  note = {arXiv:2608.01067},
  year = {2026},
  eprint = {2608.01067},
  archiveprefix = {arXiv},
}

@inproceedings{fei-fei2004learning,
  author = {Li Fei-Fei and Rob Fergus and Pietro Perona},
  title = {Learning Generative Visual Models from Few Training Examples: An Incremental Bayesian Approach Tested on 101 Object Categories},
  booktitle = CVPRW,
  pages = {178},
  year = {2004},
  doi = {10.1109/CVPR.2004.383},
}

@inproceedings{parkhi2012cats,
  author = {Omkar M. Parkhi and Andrea Vedaldi and Andrew Zisserman and C. V. Jawahar},
  title = {Cats and Dogs},
  booktitle = CVPR,
  pages = {3498--3505},
  year = {2012},
  doi = {10.1109/CVPR.2012.6248092},
}

@inproceedings{krause20133d,
  author = {Jonathan Krause and Michael Stark and Jia Deng and Li Fei-Fei},
  title = {3D Object Representations for Fine-Grained Categorization},
  booktitle = ICCVW,
  pages = {554--561},
  year = {2013},
  doi = {10.1109/ICCVW.2013.77},
}

@inproceedings{nilsback2008automated,
  author = {Maria-Elena Nilsback and Andrew Zisserman},
  title = {Automated Flower Classification over a Large Number of Classes},
  booktitle = ICVGIP,
  organization = {IEEE},
  pages = {722--729},
  year = {2008},
  doi = {10.1109/ICVGIP.2008.47},
}

@article{maji2013fine,
  author       = {Subhransu Maji and
                  Esa Rahtu and
                  Juho Kannala and
                  Matthew B. Blaschko and
                  Andrea Vedaldi},
  title        = {Fine-Grained Visual Classification of Aircraft},
  journal      = {CoRR},
  volume       = {abs/1306.5151},
  year         = {2013},
  doi          = {10.48550/ARXIV.1306.5151},
  eprinttype   = {arXiv},
  eprint       = {1306.5151},
}

@inproceedings{cimpoi2014describing,
  author = {Mircea Cimpoi and Subhransu Maji and Iasonas Kokkinos and Sammy Mohamed and Andrea Vedaldi},
  title = {Describing Textures in the Wild},
  booktitle = CVPR,
  pages = {3606--3613},
  year = {2014},
  doi = {10.1109/CVPR.2014.461},
}

@article{helber2019eurosat,
  author = {Patrick Helber and Benjamin Bischke and Andreas Dengel and Damian Borth},
  title = {EuroSAT: A Novel Dataset and Deep Learning Benchmark for Land Use and Land Cover Classification},
  journal = JSTARS,
  volume = {12},
  number = {7},
  pages = {2217--2226},
  year = {2019},
  doi = {10.1109/JSTARS.2019.2918242},
}

@techreport{soomro2012ucf101,
  author = {Khurram Soomro and Amir Roshan Zamir and Mubarak Shah},
  title = {UCF101: A Dataset of 101 Human Action Classes From Videos in The Wild},
  institution = {Center for Research in Computer Vision, University of Central Florida},
  number = {CRCV-TR-12-01},
  year = {2012},
}

@InProceedings{Xie_2019_CVPR,
author = {Xie, Cihang and Zhang, Zhishuai and Zhou, Yuyin and Bai, Song and Wang, Jianyu and Ren, Zhou and Yuille, Alan L.},
title = {Improving Transferability of Adversarial Examples With Input Diversity},
booktitle = CVPR,
month = {June},
pages = {2730--2739},
year = {2019}
}

@inproceedings{ilyas2019adversarial,
  author = {Ilyas, Andrew and Santurkar, Shibani and Tsipras, Dimitris and Engstrom, Logan and Tran, Brandon and Madry, Aleksander},
  title = {Adversarial Examples Are Not Bugs, They Are Features},
  booktitle = {Advances in Neural Information Processing Systems},
  volume = {32},
  pages = {125--136},
  year = {2019}
}

@InProceedings{fawzi2018empirical,
  author = {Fawzi, Alhussein and Moosavi-Dezfooli, Seyed-Mohsen and Frossard, Pascal and Soatto, Stefano},
  title = {Empirical Study of the Topology and Geometry of Deep Networks},
  booktitle = CVPR,
  pages = {3762--3770},
  month = {June},
  year = {2018}
}

@inproceedings{qin2019local,
  author = {Qin, Chongli and Martens, James and Gowal, Sven and Krishnan, Dilip and Dvijotham, Krishnamurthy and Fawzi, Alhussein and De, Soham and Stanforth, Robert and Kohli, Pushmeet},
  title = {Adversarial Robustness through Local Linearization},
  booktitle = {Advances in Neural Information Processing Systems},
  volume = {32},
  pages = {13824--13833},
  year = {2019}
}

@InProceedings{kurakin2017adversarial,
  author = {Kurakin, Alexey and Goodfellow, Ian and Bengio, Samy},
  title = {Adversarial Machine Learning at Scale},
  booktitle = {International Conference on Learning Representations},
  year = {2017}
}

@InProceedings{zhang2019trades,
  author = {Zhang, Hongyang and Yu, Yaodong and Jiao, Jiantao and Xing, Eric and El Ghaoui, Laurent and Jordan, Michael},
  title = {Theoretically Principled Trade-off between Robustness and Accuracy},
  booktitle = {Proceedings of the 36th International Conference on Machine Learning},
  volume = {97},
  pages = {7472--7482},
  year = {2019}
}

@InProceedings{tramer2018ensemble,
  author = {Florian Tram{\'e}r and
          Alexey Kurakin and
          Nicolas Papernot and
          Ian Goodfellow and
          Dan Boneh and
          Patrick McDaniel},
  title = {Ensemble Adversarial Training: Attacks and Defenses},
  booktitle = {International Conference on Learning Representations},
  year = {2018}
}

@InProceedings{Mirza_2026_CVPR,
  author = {Mirza, Mujtaba Hussain and D'Orazio, Antonio and Melamed, Odelia and Masi, Iacopo},
  title = {A Provable Energy-Guided Test-Time Defense Boosting Adversarial Robustness of Large Vision-Language Models},
  booktitle = CVPR,
  pages = {8598--8609},
  month = {June},
  year = {2026}
}

@InProceedings{pmlr-v306-kim26bt,
  author = {Kim, Sunoh and Um, Daeho},
  title = {{SS}-{TPT}: Stability and Suitability-Guided Test-Time Prompt Tuning for Adversarially Robust Vision-Language Models},
  booktitle = {Proceedings of the 43rd International Conference on Machine Learning},
  volume = {306},
  pages = {59088--59103},
  year = {2026},
  publisher = {PMLR}
}

@inproceedings{dong2025advsimplex,
author = {Junhao Dong and Piotr Koniusz and Yifei Zhang and Hao Zhu and Weiming Liu and Xinghua Qu and Yew-Soon Ong},
title = {Improving Zero-Shot Adversarial Robustness in Vision-Language Models by Closed-form Alignment of Adversarial Path Simplices},
booktitle = ICML,
pages = {14061--14078},
year = 2025
}

@inproceedings{liu2026adpo,
author = {Chaohu Liu and Tianyi Gui and Yu Liu and Linli Xu},
title = {{AdPO}: Enhancing the Adversarial Robustness of Large Vision-Language Models with Preference Optimization},
booktitle = ICLR,
year = 2026
}
}

\clearpage
\appendix

\twocolumn[
    \begin{center}
        \Large\bfseries Supplementary Material
    \end{center}
    \vspace{1em}
]

\section{Datasets}
\label{sec:supp_datasets}

We provide the descriptions, number of classes,
and number of test images for the eight datasets
used in our zero-shot classification experiments
in Tab.~\ref{tab:datasets}.

\begin{table}[h]
\centering
\small

\caption{All datasets involved in our experiments.}
\label{tab:datasets}
\setlength{\tabcolsep}{5pt}
\renewcommand{\arraystretch}{1.08}

\begin{tabular*}{\columnwidth}
{@{\extracolsep{\fill}}lccc@{}}
\toprule
\textbf{Dataset}
& \textbf{Description}
& \textbf{\# Classes}
& \textbf{\# Test} \\
\midrule

Caltech101
& Object images
& 100
& 2,465 \\

Pets
& Pet images
& 37
& 3,669 \\

Cars
& Car images
& 196
& 8,041 \\

Flower102
& Flower images
& 102
& 2,463 \\

Aircraft
& Aircraft images
& 100
& 3,333 \\

DTD
& Describable textures dataset
& 47
& 1,692 \\

EuroSAT
& Sentinel-2 satellite images
& 10
& 8,100 \\

UCF101
& Human action images
& 101
& 3,783 \\

\bottomrule
\end{tabular*}

\end{table}

\begin{table*}[t]
\centering
\caption{
Comparison of clean and adversarial performance
of different methods on LLaVA-1.5-7B under
$\ell_{\infty}$ perturbations ($\epsilon=4/255$).
COCO and Flickr30k are evaluated using CIDEr,
while TextVQA and VQAv2 use VQA accuracy (\%).
Clean results are evaluated on the full test sets,
while adversarial scores are computed on 500
APGD-generated adversarial examples.
The best clean results are \textbf{bolded}, and the best
robust results are \textcolor{magenta}{\textbf{highlighted}}.
}
\label{tab:llava_robustness}

\begingroup
\small
\setlength{\tabcolsep}{6pt}
\renewcommand{\arraystretch}{1.0}

{
\begin{tabular}{@{}l|cc|cc|cc|cc|cc}
\toprule

\multirow{2}{*}{\textbf{Method}}
& \multicolumn{2}{c|}{\textbf{COCO}}
& \multicolumn{2}{c|}{\textbf{Flickr30k}}
& \multicolumn{2}{c|}{\textbf{TextVQA}}
& \multicolumn{2}{c|}{\textbf{VQAv2}}
& \multicolumn{2}{c}{\textbf{Avg.}}
\\

& Clean & \cellcolor{gray!15}Rob.
& Clean & \cellcolor{gray!15}Rob.
& Clean & \cellcolor{gray!15}Rob.
& Clean & \cellcolor{gray!15}Rob.
& Clean & \cellcolor{gray!15}Rob.
\\

\midrule

CLIP
& \textbf{115.5} & \cellcolor{gray!15}2.9
& 77.5 & \cellcolor{gray!15}1.0
& \textbf{37.1} & \cellcolor{gray!15}0.0
& \textbf{74.5} & \cellcolor{gray!15}0.2
& \textbf{76.2} & \cellcolor{gray!15}1.0
\\

TeCoA~\cite{mao2023understanding} (ICLR 2023)
& 98.4 & \cellcolor{gray!15}30.3
& 57.1 & \cellcolor{gray!15}15.3
& 24.1 & \cellcolor{gray!15}8.8
& 66.9 & \cellcolor{gray!15}21.8
& 61.6 & \cellcolor{gray!15}19.1
\\

PMG-AFT~\cite{wang2024pretrained} (CVPR 2024)
& 107.8 & \cellcolor{gray!15}30.5
& 68.9 & \cellcolor{gray!15}18.2
& 29.3 & \cellcolor{gray!15}8.5
& 70.2 & \cellcolor{gray!15}23.9
& 69.1 & \cellcolor{gray!15}20.3
\\

FARE~\cite{schlarmann2024robust} (ICML 2024)
& 109.9 & \cellcolor{gray!15}31.0
& 71.1 & \cellcolor{gray!15}17.5
& 31.9 & \cellcolor{gray!15}9.1
& 71.7 & \cellcolor{gray!15}23.0
& 71.2 & \cellcolor{gray!15}20.2
\\

AdvSimplex~\cite{dong2025advsimplex} (ICML 2025)
& 111.5 & \cellcolor{gray!15}32.6
& 72.5 & \cellcolor{gray!15}18.9
& 32.1 & \cellcolor{gray!15}10.0
& 71.0 & \cellcolor{gray!15}26.1
& 71.8 & \cellcolor{gray!15}21.9
\\

AdPO~\cite{liu2026adpo} (ICLR 2026)
& 115.3 & \cellcolor{gray!15}47.6
& 75.9 & \cellcolor{gray!15}27.9
& 35.5 & \cellcolor{gray!15}17.6
& 73.6 & \cellcolor{gray!15}37.6
& 75.1 & \cellcolor{gray!15}32.7
\\

CLIP + ET3~\cite{Mirza_2026_CVPR} (CVPR 2026)
& 111.3 & \cellcolor{gray!15}61.1
& 76.1 & \cellcolor{gray!15}37.1
& 34.9 & \cellcolor{gray!15}17.1
& 73.1 & \cellcolor{gray!15}40.0
& 73.9 & \cellcolor{gray!15}38.8
\\

TTP~\cite{li2026ttp} (CVPR 2026)
& \textbf{115.5} & \cellcolor{gray!15}89.4
& 77.2 & \cellcolor{gray!15}49.8
& 36.6 & \cellcolor{gray!15}17.4
& \textbf{74.5} & \cellcolor{gray!15}55.6
& 76.0 & \cellcolor{gray!15}53.1
\\

\midrule

\textbf{OERG (Ours)}
& \textbf{115.5} & \cellcolor{gray!15}
  \textcolor{magenta}{\textbf{90.2}}
& 77.2 & \cellcolor{gray!15}
  \textcolor{magenta}{\textbf{57.5}}
& 37.0 & \cellcolor{gray!15}
  \textcolor{magenta}{\textbf{20.6}}
& \textbf{74.5} & \cellcolor{gray!15}
  \textcolor{magenta}{\textbf{59.0}}
& 76.1 & \cellcolor{gray!15}
  \textcolor{magenta}{\textbf{56.8}}
\\

\bottomrule
\end{tabular}
}
\endgroup

\vspace{1mm}
\begin{minipage}{\textwidth}
\footnotesize
\textit{Note:} Results for TeCoA and FARE are taken from~\cite{schlarmann2024robust},
while PMG-AFT, AdvSimplex, and AdPO results are
taken from~\cite{liu2026adpo}. CLIP+ET3 results are taken from~\cite{Mirza_2026_CVPR}.
CLIP, TTP, and OERG are evaluated under the same
experimental settings.
\end{minipage}

\end{table*}

\section{Evaluation on large vision-language models}

The detection and input restoration mechanisms of OERG
rely solely on local visual feature responses rather
than task-specific predictions, enabling its application
to downstream vision-language tasks beyond zero-shot
classification.
To demonstrate the versatility of OERG, we further evaluate our method on the large vision-language model LLaVA-1.5-7B. Following the established LVLM robustness protocol, we consider two image-captioning benchmarks, COCO and Flickr30k, and two visual question answering benchmarks, TextVQA and VQAv2. 
We employ OEBD and EGR for adversarial detection
and input restoration through the frozen CLIP visual
encoder, without modifying the subsequent language
generation process. Since SSTR operates on class-specific
similarity scores, it is not employed in these tasks.

As shown in Tab.~\ref{tab:llava_robustness},
our method achieves the best robust performance
on all four benchmarks. Compared with TTP,
OERG improves robust CIDEr scores by 0.8 and 7.7
on COCO and Flickr30k, respectively, and robust
VQA accuracy by 3.2 and 3.4 percentage points on
TextVQA and VQAv2, respectively.
Across the four benchmarks, OERG achieves an average
robust score of 56.8, outperforming TTP, ET3, and AdPO
by 3.7, 18.0, and 24.1 points, respectively.
Meanwhile, OERG maintains clean performance with
only a marginal decrease in the average score
from 76.2 to 76.1.
These results demonstrate the applicability of
odd--even response geometry to adversarial defense
beyond zero-shot classification.

\begin{table*}[t]
\centering
\caption{
Comparison of robust accuracy (\%) across eight
classification datasets and adversarial inference
latency (ms/image) on DTD for DBD and OERG.
Both methods are evaluated under non-adaptive
PGD-100 attacks ($\epsilon=4/255$) using CLIP
ViT-B/32 and ViT-B/16.
DBD robustness results are taken from the original
paper.
OERG uses one symmetric probe pair and
$\lambda=2$ for this comparison.
The inference latency of both methods is measured on DTD using the same NVIDIA A40 GPU.
The best robustness results are highlighted in magenta.
The latency column is shaded in gray, with lower
latency values highlighted in \textbf{bold}.
}
\label{tab:dbd_comparison}

\small
\setlength{\tabcolsep}{4pt}
\renewcommand{\arraystretch}{1.1}

\resizebox{\textwidth}{!}{
\begin{tabular}{
l|
*{9}{>{\centering\arraybackslash}m{1.6cm}|}
>{\columncolor{gray!25}\centering\arraybackslash}m{1.6cm}
}
\toprule

\textbf{Method}
& \textbf{Caltech101}
& \textbf{Pets}
& \textbf{Cars}
& \textbf{Flower102}
& \textbf{Aircraft}
& \textbf{DTD}
& \textbf{EuroSAT}
& \textbf{UCF101}
& \textbf{Avg.}
& \shortstack{\textbf{Latency (ms)}}
\\

\midrule

\multicolumn{11}{c}{
PGD-100 ($\epsilon=4/255$) on CLIP ViT-B/32
} \\
\midrule

DBD
& \textcolor{magenta}{\textbf{99.0}}
& \textcolor{magenta}{\textbf{96.2}}
& \textcolor{magenta}{\textbf{91.2}}
& \textcolor{magenta}{\textbf{94.7}}
& \textcolor{magenta}{\textbf{66.3}}
& \textcolor{magenta}{\textbf{88.3}}
& \textcolor{magenta}{\textbf{92.6}}
& 92.2
& \textcolor{magenta}{\textbf{90.1}}
& 132.33
\\

\textbf{OERG (Ours)}
& 93.8
& 89.0
& 83.5
& 86.3
& 62.0
& 84.5
& 91.4
& \textcolor{magenta}{\textbf{93.1}}
& 85.4
& \textbf{65.37}
\\

\midrule

\multicolumn{11}{c}{
PGD-100 ($\epsilon=4/255$) on CLIP ViT-B/16
} \\
\midrule

DBD
& \textcolor{magenta}{\textbf{99.4}}
& \textcolor{magenta}{\textbf{97.1}}
& \textcolor{magenta}{\textbf{93.4}}
& \textcolor{magenta}{\textbf{97.5}}
& \textcolor{magenta}{\textbf{71.9}}
& 92.3
& 93.3
& 95.9
& 92.6
& 195.50
\\

\textbf{OERG (Ours)}
& 97.3
& 94.6
& 92.0
& 96.1
& 71.7
& \textcolor{magenta}{\textbf{95.0}}
& \textcolor{magenta}{\textbf{98.3}}
& \textcolor{magenta}{\textbf{98.5}}
& \textcolor{magenta}{\textbf{92.9}}
& \textbf{59.75}
\\

\bottomrule
\end{tabular}
}
\end{table*}

\section{Comparison with DBD}
\label{sec:comparison_dbd}

Our work primarily focuses on optimization-based test-time defense, and our main experiments accordingly emphasize methods involving test-time optimization or adaptation. DBD~\cite{liu2026dbd} is a strong
test-time defense but follows an optimization-free
inference paradigm. Specifically, DBD estimates a defense direction from transformed views and applies a thresholded feature reconstruction rule with validation-calibrated hyperparameters, whereas OERG performs sample-wise gradient-based input restoration guided by local visual responses. Given this difference in inference paradigms, DBD is not included in the main experimental comparison. Nevertheless, we provide a separate comparison with DBD to further examine its effectiveness relative to OERG.          

As shown in Tab.~\ref{tab:dbd_comparison}, the relative
performance of DBD and OERG varies across visual encoder
backbones. On CLIP ViT-B/32, DBD achieves an average
robust accuracy of 90.1\%, outperforming OERG (85.4\%)
by 4.7 percentage points. On CLIP
ViT-B/16, however, OERG achieves an average robust
accuracy of 92.9\%, slightly exceeding DBD (92.6\%)
by 0.3 percentage points. 
Regarding inference efficiency, latency is measured
on DTD using an NVIDIA A40 GPU.
OERG achieves approximately 2.0$\times$ and 3.3$\times$
faster inference than DBD on ViT-B/32 and ViT-B/16,
respectively, requiring only 65.37 ms and 59.75 ms
per adversarial image.
Overall, DBD achieves higher robust accuracy on
ViT-B/32, whereas OERG slightly outperforms DBD on
ViT-B/16. Meanwhile, OERG consistently achieves
lower inference latency across both backbones. These results
demonstrate the distinct performance characteristics
of the two defense mechanisms.


\section{Additional ablation studies}

\subsection{Effect of the number of probe pairs}
To examine how the number of symmetric probe pairs
affects the overall performance of OERG, we vary
$M$ from 1 to 6, where $M$ denotes the number of
symmetric probe pairs constructed for each input. 
We evaluate classification performance using
clean accuracy and robust accuracy,
detection performance using true positive rate (TPR) and AUROC, and computational efficiency using inference latency.
AUROC quantifies the ability of the OEBD score to
discriminate between adversarial and clean samples
and serves as a threshold-independent indicator of
detection performance.

As shown in Tab.~\ref{tab:probe_ablation},
a single pair of symmetric probes already achieves
strong detection performance and adversarial
robustness, with an average robust accuracy of
83.97\%, a TPR of 99.33\%, and an AUROC of 99.68\%.
Increasing $M$ from 1 to 2 improves robust accuracy
by 0.52 percentage points to 84.49\%, but increases
inference latency by 39.8\%, from 65.37 ms to
91.39 ms per adversarial image.
Further increasing $M$ yields diminishing returns.
Although $M=4$ achieves the highest robust accuracy
of 84.52\%, it improves upon $M=1$ by only 0.55
percentage points, while increasing inference latency
to 112.52 ms.
Similarly, increasing $M$ to 6 raises TPR and AUROC
to 99.91\% and 99.89\%, respectively, but provides
limited improvements in classification robustness.
These results suggest that a single pair of symmetric
probes provides a favorable trade-off between detection
performance, adversarial robustness, and inference
efficiency.

\begin{table}[t]
\centering
\caption{Ablation study on the number of symmetric probe
pairs $M$. All experiments are conducted using CLIP
ViT-B/32. Clean accuracy (Acc.) is evaluated on clean
inputs, while robust accuracy (Rob.), TPR, and AUROC
are evaluated under PGD-100 attacks. All four metrics are averaged across eight datasets. Latency denotes the average processing time per adversarial image, measured on DTD using
an NVIDIA A40 GPU.}
\label{tab:probe_ablation}
\resizebox{\columnwidth}{!}{
\begin{tabular}{c|ccccc}
\toprule
$M$ & Acc. $\uparrow$
& Rob. $\uparrow$
& TPR $\uparrow$
& AUROC $\uparrow$
& Latency (ms) $\downarrow$ \\
\midrule
1 & 56.82 & 83.97 & 99.33 & 99.68 & \textbf{65.37} \\
2 & 56.84 & 84.49 & 99.76 & 99.79 & 91.39 \\
3 & 56.84 & 84.45 & 99.83 & 99.83 & 107.22 \\
4 & 56.81 & \textbf{84.52} & 99.89 & 99.86 & 112.52 \\
5 & 56.86 & 84.48 & 99.89 & 99.87 & 122.22 \\
6 & \textbf{56.87} & 84.48 & \textbf{99.91}
  & \textbf{99.89} & 145.64 \\
\bottomrule
\end{tabular}
}
\end{table}

\begin{figure}[t]
    \centering
    \includegraphics[width=\linewidth]
    {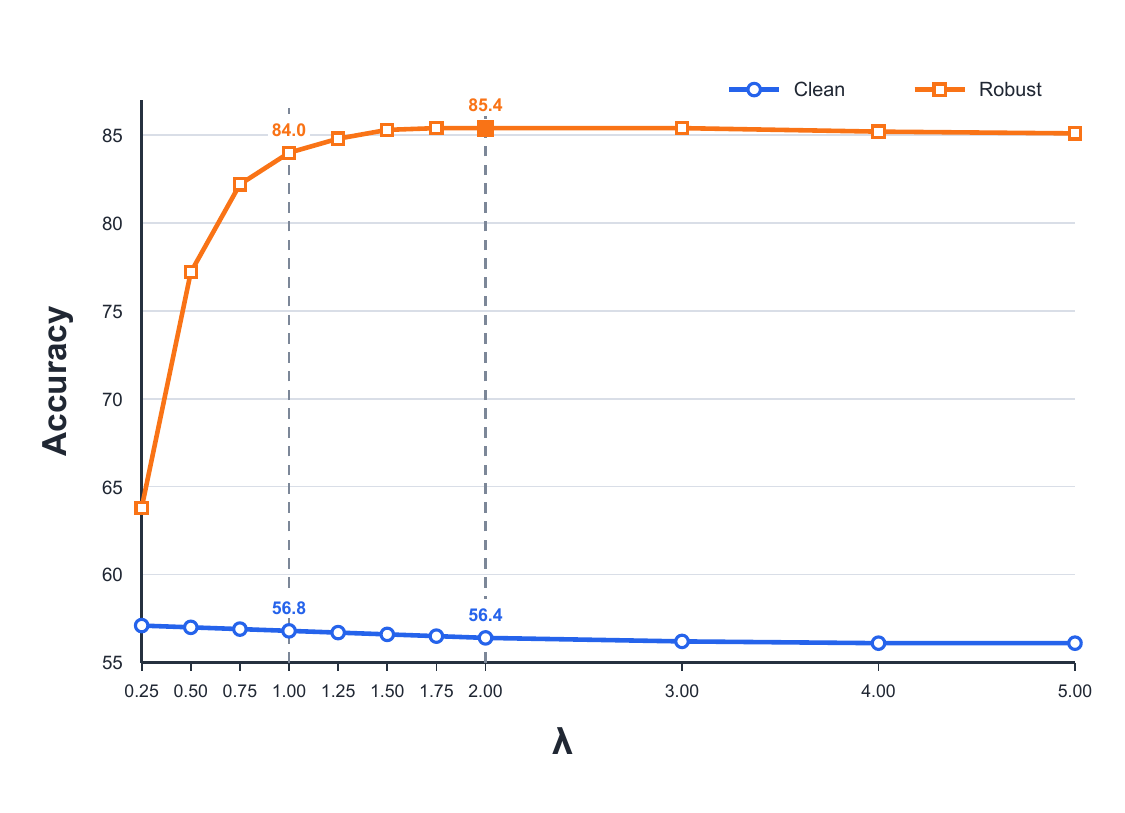}
    \caption{
    Effect of the SSTR extrapolation coefficient
    $\lambda$ on clean and robust accuracy.
    }
    \label{fig:lambda_ablation}
\end{figure}

\subsection{Effect of the SSTR extrapolation coefficient}

We further investigate the effect of the extrapolation
coefficient $\lambda$ on clean and robust accuracy,
varying it from 0.25 to 5.0 while keeping all other
hyperparameters fixed.
As shown in Fig.~\ref{fig:lambda_ablation},
robust accuracy increases substantially as $\lambda$
increases from 0.25 to 1.0, reaching 84.0\% with
a clean accuracy of 56.8\%.
Increasing $\lambda$ to 2.0 further improves robust
accuracy to 85.4\%, but reduces clean accuracy to
56.4\%.
Beyond $\lambda=2$, robust accuracy plateaus at
approximately 85.1\%--85.4\%, while clean accuracy
continues to decline slightly.
These results indicate that semantic score
extrapolation effectively improves adversarial
robustness, while larger extrapolation coefficients
provide diminishing returns at the cost of clean
accuracy.

\begin{figure}[t]
    \centering
    \includegraphics[width=\linewidth]{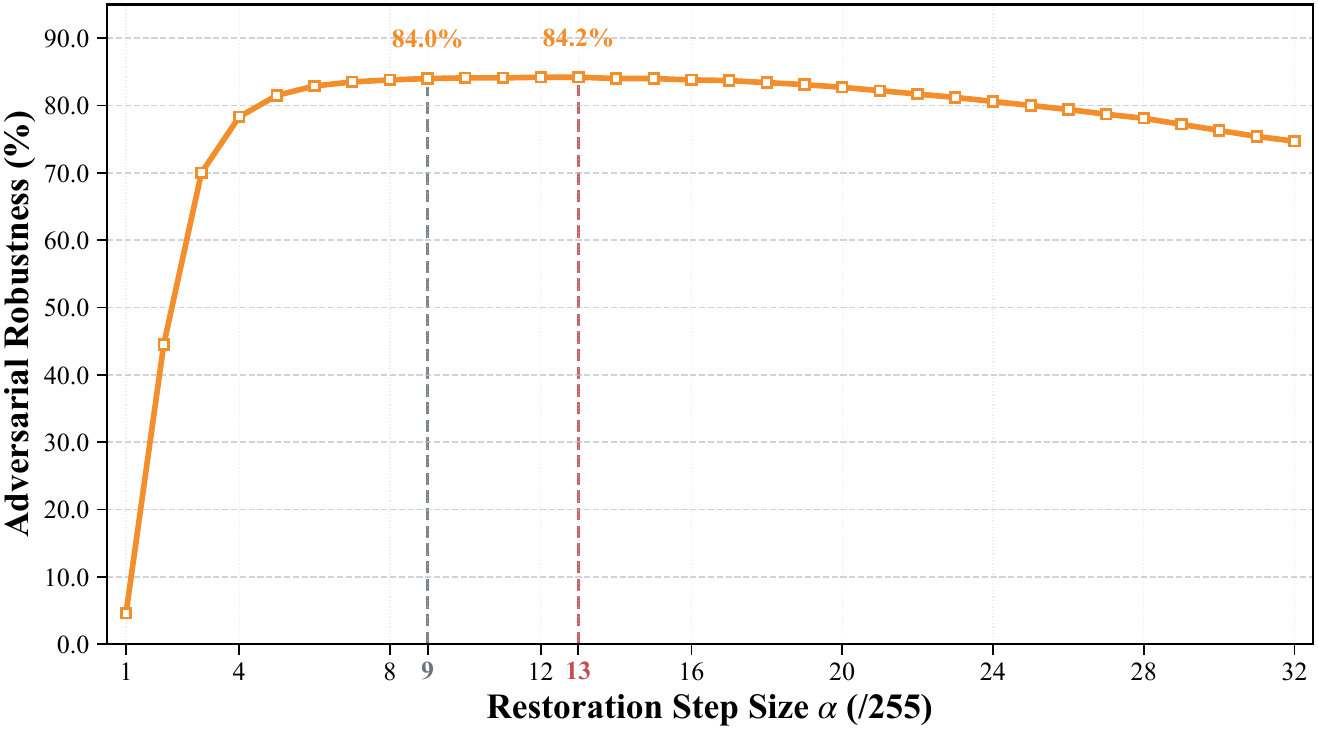}
    \caption{
    Effect of the restoration step size $\alpha$
    on adversarial robustness.
    }
    \label{fig:alpha_ablation}
\end{figure}

\subsection{Effect of the restoration step size}
\label{sec:alpha_ablation}

We further investigate the effect of varying
$\alpha$ from $1/255$ to $32/255$ on adversarial
robustness while keeping all other hyperparameters
fixed.
As shown in Fig.~\ref{fig:alpha_ablation},
increasing the restoration step size substantially
improves robust accuracy, particularly when
$\alpha$ increases from $1/255$ to $5/255$.
The robust accuracy reaches 84.0\% at
$\alpha=9/255$ and peaks at 84.2\% at
$\alpha=13/255$.
However, further increasing $\alpha$ provides
no substantial improvement and eventually leads
to a gradual decline in robust accuracy.
Although $\alpha=13/255$ achieves slightly higher
robust accuracy, its larger restoration step may
introduce greater visual distortion to the input
images.
We therefore adopt $\alpha=9/255$ throughout
the main experiments, achieving near-peak
adversarial robustness with a smaller restoration
step size, while limiting potential visual distortion.

\end{document}